\documentclass{article}
\PassOptionsToPackage{table,dvipsnames}{xcolor}
\usepackage{iclr2027_conference,times}

\usepackage{amsmath,amsfonts,bm}

\def\eqref#1{equation~\ref{#1}}

\def\1{\bm{1}}

\DeclareMathAlphabet{\mathsfit}{\encodingdefault}{\sfdefault}{m}{sl}
\SetMathAlphabet{\mathsfit}{bold}{\encodingdefault}{\sfdefault}{bx}{n}

\usepackage{xcolor}
\definecolor{cellred}{RGB}{255, 204, 201}
\definecolor{cellorange}{RGB}{255, 228, 207}
\definecolor{cellyellow}{RGB}{254, 255, 211}

\usepackage{hyperref}
\usepackage{url}
\usepackage{graphicx}
\usepackage{booktabs}
\usepackage{amsmath}
\usepackage{amssymb}
\usepackage{ulem}
\usepackage{multirow}

\renewcommand{\eqref}[1]{(\ref{#1})}

\title{Latent Bridge Trajectory Distillation for 3D Super-Resolution}

\author{
Zhe Xiao$^{1,*}$,
Jun Xiao$^{2,*}$,
Jiarong Lian$^{3}$,
Yushen Zuo$^{2}$,
Hao Xie$^{2}$,
Kin-Man Lam$^{2}$\\[0.5em]
$^{1}$Carnegie Mellon University\\
$^{2}$The Hong Kong Polytechnic University\\
$^{3}$The Chinese University of Hong Kong, Shenzhen\\[0.3em]
$^{*}$Equal contribution
}

\iclrfinalcopy
\begin{document}

\maketitle

\begin{abstract}
Synthesizing high-resolution (HR) novel views from given low-resolution (LR) observations with known camera poses is intrinsically ill-posed. Existing 3D Gaussian Splatting (3DGS) super-resolution (SR) methods typically incorporate pretrained restoration priors into the optimization process. However, conventional diffusion-based restoration methods follow a noise-to-HR trajectory that is poorly aligned with the 3DGS optimization initialized from LR observations, and HR details inferred independently across views can be inconsistent. To address these issues, we propose \emph{Latent Bridge Trajectory Distillation (LBTD)}, which progressively distills restoration knowledge along an LR-anchored restoration trajectory into the 3D representation. Specifically, a multi-view latent bridge transports LR observations directly toward the HR distribution, while a cross-view adapter enables pose-nearest views to exchange complementary information for more consistent detail recovery. Trajectory distillation then maintains a persistent bridge trajectory across successive 3DGS optimization stages, where clean HR images are estimated at intermediate steps and updated 3D renderings are fed back to advance the trajectory. For detail enhancement, we propose detail-aware Gaussian splitting, which allocates finer primitives along directions where SR supervision reveals structures beyond the evidence available in the LR observations. Experiments show that LBTD achieves state-of-the-art performance, outperforming 3DSR by 0.31--0.89\,dB in PSNR while using fewer Gaussians. In addition, LBTD recovers richer details with fewer distortions, leading to sharper and more faithful HR renderings.

\end{abstract}

\section{Introduction}
Novel view synthesis aims to generate photorealistic images of a 3D scene from unseen viewpoints given multi-view observations with known camera poses, and is widely used in applications such as virtual reality, cinematic production, and digital content creation. Recently, 3D Gaussian Splatting (3DGS)~\citep{kerbl20233d} has emerged as a dominant approach for this task because of its high rendering quality and real-time efficiency. In practical scenarios, however, multi-view images are often captured at limited resolution due to sensor constraints, whereas downstream applications increasingly demand high-resolution (HR) renderings with fine-grained details. Therefore, reconstructing a high-quality 3D representation from low-resolution (LR) observations with known poses for photorealistic HR novel-view rendering is an important problem with substantial industrial value.

\begin{figure*}[htpb]
\centering
\includegraphics[width=1\textwidth]{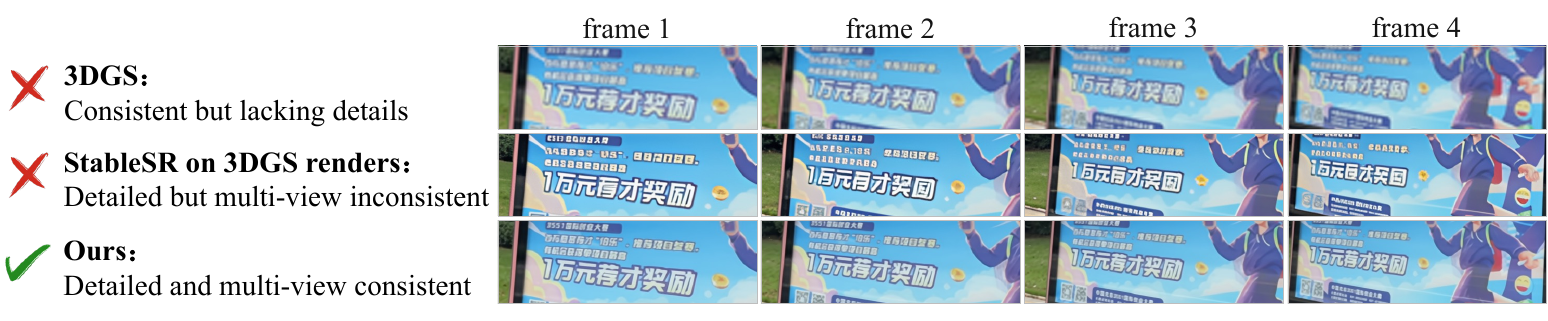}
\caption{
Comparison of multi-view consistency between existing methods and our method.
}
\label{fig:qual_dl3dv_multiview}
\end{figure*}

In the absence of HR observations, optimizing 3DGS solely from LR inputs is insufficient to generate high-frequency details of a 3D scene, which often results in over-smoothed outputs. Existing 3D super-resolution (3D SR) methods therefore incorporate pretrained image or video SR priors, including pseudo-HR supervision with sub-pixel constraints~\citep{feng2024srgs}, reliability-aware SR guidance~\citep{splatsure2025}, and video-based generative models for improved cross-view consistency~\citep{shen2024supergaussian,ko2025sequence}. More recent approaches tighten the coupling between diffusion-based SR and 3D reconstruction by distilling generative priors into 3DGS~\citep{yu2024gaussiansr} or interleaving diffusion sampling with 3D optimization~\citep{threedsr2025}. Despite this tighter coupling, existing generative 3D SR methods typically follow a noise-to-HR trajectory that is poorly aligned with an LR-initialized 3D representation. Their intermediate guidance is not explicitly anchored to the observed LR scene, which weakens the transfer of high-frequency details and introduces structural artifacts during 3D optimization. Additionally, as SR is inherently ill-posed, the independently restored HR images from different viewpoints are often inconsistent, providing conflicting supervision for 3DGS optimization and potentially causing distortions and floaters, as illustrated in Fig.~\ref{fig:qual_dl3dv_multiview}. These limitations motivate an LR-anchored, multi-view restoration trajectory that co-evolves with the 3D representation.

\vspace{-5pt}

\vspace{-5pt}
In this paper, we propose \emph{Latent Bridge Trajectory Distillation (LBTD)},
which reformulates 3DGS SR as progressive distillation along an
LR-to-HR restoration trajectory. LBTD consists of three components: a
multi-view latent bridge SR model, trajectory distillation, and detail-aware
Gaussian splitting. Specifically, the proposed multi-view latent bridge SR model directly transports LR observations toward the corresponding HR domain, while a cross-view adapter enables pose-nearest views to exchange complementary information throughout the trajectory to improve multi-view consistency. This model effectively improves rendering quality while generating multi-view consistent content. During 3DGS optimization, trajectory distillation progressively transfers the LR-to-HR restoration process into 3DGS by maintaining persistent bridge states across successive optimization stages. Pseudo-HR images estimated at intermediate steps supervise 3D reconstruction, while updated 3D renderings are fed back to advance the subsequent bridge states. This closed-loop interaction allows the restoration trajectory and the 3D representation to evolve jointly.

The main contributions of this paper are summarized as follows:
\begin{enumerate}
    \item We propose a multi-view latent bridge SR model that directly transports LR observations toward the HR domain while enabling information interaction among pose-nearest views, effectively improving output consistency and rendering quality.
    \item We introduce trajectory distillation to progressively transfer the restoration process into 3DGS through stage-wise supervision and 3D feedback, allowing SR guidance and the 3D representation to evolve jointly.
    \item We develop a detail-aware Gaussian splitting strategy that allocates finer primitives along directions where SR supervision reveals details absent from LR observations. Experiments show that LBTD achieves state-of-the-art performance, outperforming 3DSR by $0.31$--$0.89$\,dB in PSNR while using fewer Gaussians. Our method produces richer details with fewer distortions, yielding superior visual quality.

\end{enumerate}

\section{Related Works}

\subsection{3D Gaussian Splatting and Density Control}

Novel view synthesis reconstructs a scene representation from posed images for
rendering unseen viewpoints. NeRF~\citep{mildenhall2020nerf} represents scenes
using implicit radiance fields, while 3D Gaussian Splatting
(3DGS)~\citep{kerbl20233d} employs explicit anisotropic Gaussian primitives
and differentiable rasterization for real-time rendering. Extensions such as
Mip-Splatting~\citep{yu2024mip} further improve rendering robustness across
sampling rates and output resolutions. Since the initial Gaussian set is insufficient to represent all scene details,
3DGS periodically performs adaptive densification according to accumulated
positional gradients. Subsequent methods improve this process by designing
better densification signals. AbsGS~\citep{ye2024absgs} alleviates gradient
cancellation using homodirectional gradients, Pixel-GS~\citep{zhang2024pixelgs}
incorporates pixel coverage and camera distance, and
GDAGS~\citep{zhou2026gdags} exploits gradient-direction coherence to distinguish
splitting from cloning. SteepGS~\citep{wang2025steepgs} further modifies the
splitting operation by determining offspring placement using a per-Gaussian
splitting matrix. In contrast, our method targets the additional
representational demand introduced specifically by super-resolution. We retain
the underlying densification criterion but determine the splitting direction
from the accumulated pseudo-HR positional-gradient component that is orthogonal
to the LR-fidelity gradient, thereby allocating finer primitives along
directions where new high-frequency structures are required.

\subsection{3D Super-Resolution and Bridge Models}

3D super-resolution reconstructs an HR scene representation from posed LR
observations. Early NeRF-based methods recover missing details through
multi-view sub-pixel information~\citep{wang2022nerfsr}, view-consistent detail
generation~\citep{han2023supernerf}, or iterative diffusion-guided
restoration~\citep{lee2024disrnerf}. More recent methods incorporate pretrained
image or video SR priors into 3DGS. SRGS~\citep{feng2024srgs} combines
pseudo-HR supervision with sub-pixel constraints, while
GaussianSR~\citep{yu2024gaussiansr} distills a diffusion prior through score
distillation. SuperGaussian~\citep{shen2024supergaussian} and Sequence
Matters~\citep{ko2025sequence} exploit video SR to obtain more coherent
multi-view supervision, whereas SplatSuRe~\citep{splatsure2025} selectively
applies SR guidance according to the sampling fidelity of the LR observations.
3DSR~\citep{threedsr2025} establishes a tighter interaction by alternating
diffusion-based SR sampling with 3DGS optimization and feeding reconstructed
views into subsequent denoising states.

Bridge models provide an alternative to noise-initialized restoration by
directly transporting samples between source and target distributions.
I$^2$SB~\citep{liu2023i2sb} constructs Schr\"odinger bridges for paired image
restoration, while Diffusion Schr\"odinger Bridge
Matching~\citep{shi2023diffusion} and Denoising Diffusion Bridge
Models~\citep{zhou2024denoising} develop related source-to-target diffusion
formulations. Latent Bridge Matching~\citep{chadebec2025lbm} performs bridge
matching in the latent space of a pretrained autoencoder, enabling efficient
high-resolution image-to-image translation. Our method differs from both
existing 3D SR and bridge-based restoration approaches. We construct a
\emph{multi-view LR-to-HR latent bridge} that enables the retrieval of complementary
information from pose-nearest observations and progressively distill a
persistent bridge trajectory into 3DGS, allowing the restoration process and
the 3D representation to evolve jointly.

\section{Proposed Methodology}

\subsection{Preliminaries}
\label{sec:prelim}

\paragraph{3D Gaussian Splatting}
3D Gaussian Splatting (3DGS)~\citep{kerbl20233d} represents a scene as a set of 
$N$ anisotropic 3D Gaussians and renders novel views through differentiable 
rasterization. The $i$-th Gaussian is centered at 
$\mu_i\in\mathbb{R}^{3}$ with covariance $\Sigma_i\in\mathbb{R}^{3\times3}$ and is defined as $ G_i(\mathbf{x})=\exp\!\left(-\frac{1}{2}(\mathbf{x}-\mu_i)^{\top}\Sigma_i^{-1}(\mathbf{x}-\mu_i)\right)$. The covariance is factorized as  $\Sigma_i = R_i S_i S_i^{\top}R_i^{\top}$, where $S_i=\operatorname{diag}(s_i)$ and $R_{i}$ determine the scales and orientation of the principal axes, respectively. In addition, each Gaussian stores an opacity $o_i$ and spherical-harmonic coefficients $c_i$ for view-dependent appearance. During rendering, the Gaussians are projected onto the image plane and composited in depth order, i.e., $C(\mathbf{p}) = \sum_{i=1}^{N}c_i \alpha_i \prod_{j=1}^{i-1}(1-\alpha_j)$, where $\alpha_i=o_i G_i'(\mathbf{p})$ and $G_i'$ denotes the projected 2D Gaussian evaluated at pixel $\mathbf{p}$. Given a supervision image $Y$ and a rendered image $R$, the Gaussian attributes are optimized with the loss defined as follows:
\begin{equation}
    \mathcal{L}_{\mathrm{GS}}(R,Y)
    =
    (1-\lambda)\|R-Y\|_1
    +
    \lambda
    \mathcal{L}_{\mathrm{D\text{-}SSIM}}(R,Y).
    \label{eq:gsloss}
\end{equation}

\paragraph{Latent Bridge Matching}
Latent Bridge Matching (LBM)~\citep{chadebec2025lbm} learns a generative transport process between paired source and target distributions in the latent space of a pretrained autoencoder. Given paired samples $(x^{\mathrm{src}},x^{\mathrm{tgt}})\sim\Pi$, where $\Pi$ denotes a coupling between the source and target distributions, these two samples are encoded as $z^{\mathrm{src}}=E(x^{\mathrm{src}})$ and
$z^{\mathrm{tgt}}=E(x^{\mathrm{tgt}})$, where $E(\cdot)$ denotes a pre-trained encoder. For $t\in[0,1]$, a Brownian bridge connecting the source at $t=0$ and the target at $t=1$ is defined as
\begin{equation}
    z_t = (1-t)z^{\mathrm{src}} + t z^{\mathrm{tgt}} + \eta\sqrt{t(1-t)}\,\epsilon, \qquad \epsilon\sim\mathcal{N}(0,I),
    \label{eq:bridge_state}
\end{equation}
where $\eta$ controls the bridge stochasticity. The perturbation vanishes at
both endpoints, yielding $z_0=z^{\mathrm{src}}$ and
$z_1=z^{\mathrm{tgt}}$. Conditioned on the target endpoint, the corresponding
bridge drift is 
\begin{equation}
    v^{*}(z_t,t;z^{\mathrm{tgt}}) = \frac{z^{\mathrm{tgt}}-z_t}{1-t} \qquad 0\leq t<1.
    \label{eq:bridge_target_drift}
\end{equation}
LBM learns a neural drift field $v_{\theta}$ by minimizing the loss defined as follows:
\begin{equation}
    \mathcal{L}_{\mathrm{LBM}}
    =
    \mathbb{E}
    \left[
    \left\|
    v_{\theta}(z_t,t)
    -
    v^{*}(z_t,t;z^{\mathrm{tgt}})
    \right\|_2^2
    \right].
    \label{eq:bridge_matching_loss}
\end{equation}
The learned velocity field transports the source data toward the corresponding target distribution and,
from any intermediate state, the target endpoint is estimated as follows:
\begin{equation}
    \widehat z^{\mathrm{tgt}}
    =
    z_t+(1-t)v_{\theta}(z_t,t).
    \label{eq:bridge_endpoint_estimate}
\end{equation}
The corresponding target image is obtained by decoding $\widehat x^{\mathrm{tgt}}=D(\widehat z^{\mathrm{tgt}})$. By performing transport in the latent space, LBM substantially reduces the dimensionality of the transport process and enables efficient high-resolution image-to-image generation. In Sec.~\ref{sec:lbtd}, we specialize this formulation to super-resolution by treating LR and HR images as the source and target distributions, respectively, and further extend it to a multi-view bridge model.

\subsection{Latent Bridge Trajectory Distillation (LBTD) }
\label{sec:lbtd}
\begin{figure*}[t]
\centering
\includegraphics[width=\textwidth]{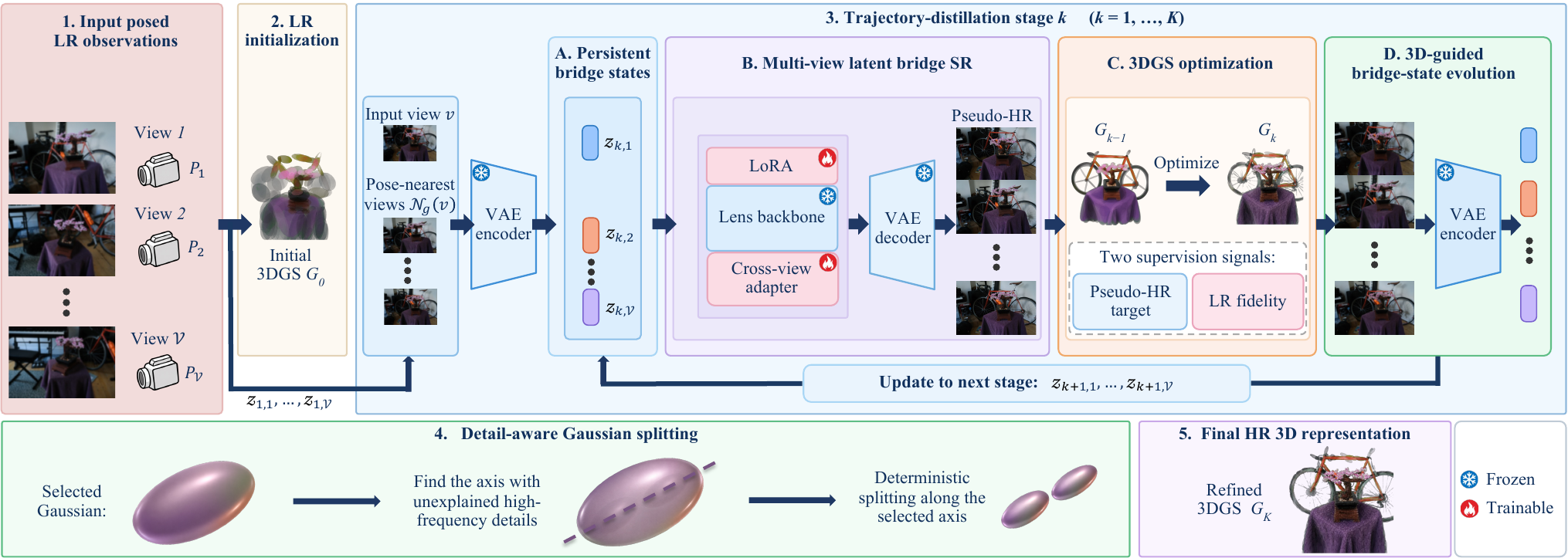}
\caption{\textbf{Overall pipeline of LBTD.}
After LR initialization, LBTD alternates multi-view bridge prediction,
3DGS distillation with detail-aware splitting, and rendering feedback along
a persistent LR-to-HR restoration trajectory.}
\label{fig:pipeline_overall}
\end{figure*}

Given $\mathcal{V}$ posed LR observations
$\mathcal{D}=\{(I_\nu^{\mathrm{LR}},P_\nu)\}_{\nu=1}^{\mathcal{V}}$, where
$I_\nu^{\mathrm{LR}}$ and $P_\nu$ denote the $\nu$-th LR image and its
corresponding camera pose, respectively, our goal is to reconstruct a 3D Gaussian representation $\mathcal{G}$ for HR novel-view rendering. Since corresponding HR observations are unavailable during scene reconstruction, we propose \emph{Latent Bridge Trajectory Distillation (LBTD)}, which couples a multi-view latent bridge SR model with 3DGS optimization and distills an LR-to-HR restoration trajectory into the evolving 3D representation, as illustrated in Fig.~\ref{fig:pipeline_overall}. 

Specifically, LBTD initializes both the 3D Gaussian representation and persistent bridge states from the LR observations, and then alternates among multi-view pseudo-HR prediction, 3DGS optimization with detail-aware Gaussian splitting, and 3D rendering feedback over $K$ stages. Through this recurrent interaction, the restoration trajectory and the 3D representation evolve jointly toward a coherent HR reconstruction. We next describe the multi-view latent bridge SR model, trajectory distillation, and detail-aware Gaussian splitting in detail.

\subsubsection{Multi-view Latent Bridge SR Model}
\label{sec:multi_view_bridge}

We first specialize the latent bridge formulation introduced in Sec.~\ref{sec:prelim} to image super-resolution and further extend it to multi-view restoration. Given an LR observation $I_v^{\mathrm{LR}}$, we bicubically upsample it to the target resolution and encode it as the source endpoint, $z_v^{\mathrm{src}}=E(\mathcal{F}_{\uparrow s}(I_v^{\mathrm{LR}}))$, while its corresponding HR image defines the target endpoint, $z_v^{\mathrm{tgt}}=E(I_v^{\mathrm{HR}})$. We instantiate the bridge model using Lens~\citep{chen2026lens}, which consists of a frozen autoencoder and a pretrained multimodal Transformer backbone. Rather than fine-tuning the entire backbone, we adopt low-rank adaptation (LoRA) modules~\citep{hu2022lora} and train them on 2D super-resolution data. Following SeeSR~\citep{wu2024seesr}, we use a degradation-aware prompt extractor to obtain semantic tags from $I_v^{\mathrm{LR}}$. These tags are inserted into the fixed prompt ``a high-resolution, sharp, photorealistic photograph of [tags]''. The resulting prompt is
encoded by GPT-OSS-20B~\citep{agarwal2025gpt} to provide the semantic condition $c_v$. 

Although this LR-anchored bridge provides effective single-image restoration, independently restoring different views may still produce inconsistent content across views. We therefore extend it to a multi-view bridge by allowing each input view to retrieve complementary information from its pose-nearest observations. 
Specifically, we form fixed groups of $G$ views using camera-pose
distances. For a view $v$ in group $\mathcal{V}_g$, we define
$\mathcal{N}_g(v)=\mathcal{V}_g\setminus\{v\}$ as its reference-view set.
For the tokens of target view $v$ at block $\ell$, we construct the
reference-token bank $H_{\ell,\mathcal{N}_g(v)}$ by concatenating the tokens of its
neighboring views:
\begin{equation}
    H_{\ell,\mathcal{N}_g(v)}
    =
    \operatorname{Concat}
    \left(
        \{h_{\ell,u}\}_{u\in\mathcal{N}_g(v)}
    \right),
    \label{eq:reference_token_bank}
\end{equation}
where $h_{\ell,u}\in\mathbb{R}^{L\times d}$ denotes the $L$ tokens of
view $u$ at block $\ell$, each token of dimension $d$.
We use a cross-view adapter, using the target-view tokens as queries to retrieve complementary information from the reference bank through cross attention, which is computed as follows:
\begin{equation}
    a_{\ell,v}
    =
    \operatorname{CrossAttn}_{\ell}
    \left(h_{\ell,v},H_{\ell,\mathcal{N}_g(v)}\right),
    \qquad
    h_{\ell,v}^{\mathrm{out}}
    =
    h_{\ell,v}^{\mathrm{base}}
    +
    \gamma_{\ell}a_{\ell,v},
    \label{eq:cross_view_adapter}
\end{equation}
where $h_{\ell,v}^{\mathrm{base}}$ denotes the output of the original Lens branch, $a_{\ell,v}$ is the retrieved cross-view feature, and $\gamma_{\ell}$ is a learnable scalar.
The same operation is applied symmetrically to all
views in $\mathcal{V}_g$, allowing each view to generate its own representation while selectively aggregating complementary information from the other views in the group. Consequently, more consistent high-frequency details can be inferred using information shared across overlapping views, further enhancing visual quality for subsequent 3D reconstruction.

The multi-view latent SR bridge is optimized using the bridge-matching objective together with an auxiliary perceptual loss, defined as follows:
\begin{equation}
    \mathcal{L}_{\mathrm{SR}}
    =
    \mathcal{L}_{\mathrm{LBM}}
    +
    \lambda_p
    \mathcal{L}_{\mathrm{LPIPS}}
    \left(
        \widehat I_v^{\mathrm{HR}},
        I_v^{\mathrm{HR}}
    \right),
    \label{eq:sr_training_loss}
\end{equation}
where $\widehat I_v^{\mathrm{HR}}$ denotes the estimated HR image.

\subsubsection{Trajectory Distillation}
\label{sec:trajectory_distillation}
To transfer the trained multi-view latent bridge SR model into the 3D representation, we introduce \emph{trajectory distillation}, which couples the LR-to-HR restoration trajectory with successive stages of 3DGS optimization. Rather than supervising 3DGS only with the final SR output, we align the bridge sampling intervals with \(K\) stages of 3DGS optimization and maintain a persistent bridge state for each input view. 
As a result, the LR-to-HR restoration trajectory evolves jointly
with the 3D representation, rather than being independently
restarted at each stage.

\paragraph{Initialization and stage-wise distillation.}
We first initialize the Gaussian representation using the observed LR images
upsampled to the target resolution by minimizing the loss:
\begin{equation}
    \mathcal{L}_{\mathrm{init}}
    =
    \frac{1}{\mathcal{V}}
    \sum_{v=1}^{\mathcal{V}}
    \mathcal{L}_{\mathrm{GS}}
    \left(
        \mathcal{R}(\mathcal{G},P_v),
        \mathcal{F}_{\uparrow s}(I_v^{\mathrm{LR}})
    \right),
    \label{eq:lr_initialization}
\end{equation}
yielding the LR-initialized representation $\mathcal{G}_0$. 
We adopt an increasing bridge schedule
$0=t_1<t_2<\cdots<t_{K+1}=1$ and initialize the bridge state
of view $v$ as $z_{1,v}=z_v^{\mathrm{src}}$.
At stage $k$, a sampling step updates $z_{k,v}$ to $z_{k+1,v}$
and returns the clean HR prediction
$\widehat{I}_{k,v}^{\mathrm{HR}}
=\widehat{I}_{v}^{\mathrm{HR}}(z_{k,v},t_k)$ for each view.
We optimize the Gaussian representation using these predictions
and the original LR observations:
\begin{equation}
    \mathcal{L}_{k}
    =
    \frac{1}{\mathcal{V}}\sum_{v=1}^{\mathcal{V}}
    \Big[
    \mathcal{L}_{\mathrm{GS}}
    \left(
        \mathcal{R}(\mathcal{G},P_v),
        \widehat{I}_{k,v}^{\mathrm{HR}}
    \right)
    +
    \lambda_{\mathrm{LR}}
    \mathcal{L}_{\mathrm{GS}}
    \left(
        \mathcal{F}_{\downarrow s}
        \left(\mathcal{R}(\mathcal{G},P_v)\right),
        I_v^{\mathrm{LR}}
    \right)
    \Big].
    \label{eq:trajectory_distillation_loss}
\end{equation}

We update the Gaussian representation from
$\mathcal{G}_{k-1}$ to $\mathcal{G}_k$ by minimizing
Eq.~\eqref{eq:trajectory_distillation_loss}.
The pseudo-HR term guides the model to recover missing high-frequency
information, 
while the LR-fidelity term anchors the output to the actual LR observations.
\paragraph{3D-guided trajectory evolution.}
After each distillation stage, the updated scene is rendered as
$R_{k,v}=\mathcal{R}(\mathcal{G}_k,P_v)$ and fed back into the bridge
trajectory. To achieve this, we estimate the velocity of the rendered output obtained from intermediate steps, computed as follows:
\begin{equation}
    \widetilde{v}_{k,v}
    =
    \begin{cases}
    v_{\theta,\phi}^{\mathrm{MV}}
    \left(
        z_{1,v};
        \mathbf{Z}_{t_1,\mathcal{N}_g(v)}^{g},
        t_1,
        c_v
    \right),
    & k=1, \\[6pt]
    \displaystyle
    \frac{
        E(R_{k-1,v})-z_{k,v}
    }{
        1-t_k
    },
    & k\geq2,
    \end{cases}
    \label{eq:trajectory_feedback_velocity}
\end{equation}

where $v_{\theta,\phi}^{\mathrm{MV}}$ denotes the velocity estimated by the multi-view latent bridge SR model, and $\mathbf{Z}_{t_{1}, \mathcal{N}_g(v)}^{g}$ denotes the latent representations of the pose-nearest views at time $t_{1}$.
For $k=1$, the velocity predicted by the multi-view bridge model is directly adopted, while
for $k\geq2$, the velocity is computed using the encoded rendering as the target
estimate.
The persistent bridge state is then updated from $t_k$ to $t_{k+1}$
using
$z_{k+1,v}=z_{k,v}+(t_{k+1}-t_k)\widetilde{v}_{k,v}$. In this way, the evolving 3D representation directly influences
the subsequent restoration trajectory, constraining bridge states with
content that can be coherently represented in the shared scene. By repeatedly performing this process, LBTD threads a single persistent LR-to-HR trajectory through successive 3DGS optimization stages, which allows the restoration guidance and the 3D representation to progressively refine each other.

\subsubsection{Detail-Aware Gaussian Splitting}
\label{sec:detail_aware_splitting}
By leveraging the trained multi-view bridge SR model, trajectory distillation effectively introduces high-frequency information into the 3D representation. This requires 3DGS to allocate additional representational capacity to regions where finer structures are needed. However, conventional 3DGS places the children of a selected Gaussian by randomly sampling from the parent distribution, without considering the spatial directions in which SR supervision requires additional refinement. To address this limitation, we propose \emph{detail-aware Gaussian splitting}, which uses the discrepancy between pseudo-HR and LR supervision to determine how each selected Gaussian should be refined.

\paragraph{Detail-specific splitting direction.}
During trajectory distillation, the pseudo-HR and the LR-fidelity terms in 
Eq.~\eqref{eq:trajectory_distillation_loss} provide complementary supervision:
the former introduces missing high-frequency structures, whereas the latter 
constrains content supported by the observations. For the $i$-th Gaussian at the $n$-th 
optimization iteration, let $g_{i,n}^{\mathrm{HR}}$ and 
$g_{i,n}^{\mathrm{LR}}$ denote the corresponding gradients with respect to its 
position $\mu_i$. We extract the component of the pseudo-HR gradient that is orthogonal to the 
LR-fidelity gradient as follows:
\begin{equation}
    q_{i,n}
    =
    g_{i,n}^{\mathrm{HR}}
    -
    \frac{
        \left\langle g_{i,n}^{\mathrm{HR}},g_{i,n}^{\mathrm{LR}}\right\rangle
    }{
        \left\|g_{i,n}^{\mathrm{LR}}\right\|_2^2
    }
    g_{i,n}^{\mathrm{LR}},
    \label{eq:detail_specific_gradient}
\end{equation}
where $q_{i,n}$ represents the position-update direction given by the component of the pseudo-HR positional
gradient orthogonal to the current LR-fidelity gradient.
Since individual gradients may be noisy and view-dependent, we accumulate their outer products between consecutive densification operations:
\begin{equation}
    M_i
    =
    \sum_{n\in\mathcal{T}_i}
    q_{i,n}q_{i,n}^{\top}, \quad j_i^{\star}
    =
    \arg\max_{j\in\{1,2,3\}}
    d_{i,j}^{\top}M_i d_{i,j}, \quad 
    a_i=d_{i,j_i^{\star}},
\label{eq:detail_axis_selection}
\end{equation}
where $\mathcal{T}_i$ denotes the set of iterations during which Gaussian $i$ is 
visible, and $\{d_{i,1},d_{i,2},d_{i,3}\}$ are the principal axes defined by 
$R_i$. Thus, $a_i$ corresponds to the principal direction 
receiving the strongest accumulated SR-specific refinement signal. 

\paragraph{Deterministic splitting.}
Given the selected axis $a_i$, we replace random child placement with a 
symmetric deterministic split. The child Gaussian centers $\mu_i^{\prime}$ are initialized as follows:
\begin{equation}
    \mu_i^{\prime} = \mu_i \pm \beta s_{i,a}a_i,
\end{equation}
where $\beta$ controls the displacement of the child Gaussians from the parent center. Meanwhile, the scale along the selected direction is reduced as $s_{i,a}^{\prime}=\frac{s_{i,a}}{\kappa}$, where $\kappa > 1$ is the shrinkage factor, while the scales along the remaining two principal axes remain unchanged. 
Both children are initialized with an opacity of $o_i^{\prime}=1-\sqrt{1-o_i}$ and directly inherit the remaining attributes from the parent.
In essence, the proposed strategy preserves the standard densification criterion while replacing random child placement with SR-guided directional refinement. Consequently, additional Gaussian capacity is allocated along directions where trajectory distillation consistently reveals missing high-frequency structures, without introducing any additional learnable parameters.

\section{Experiments and Analysis}
\label{sec:exp}

\subsection{Experiment Setup}

\paragraph{Datasets.}
We evaluate our method on four benchmarks: Mip-NeRF~360~\citep{barron2022mip},
DL3DV~\citep{ling2024dl3dv}, LLFF~\citep{mildenhall2019llff}, and
Tanks\,\&\,Temples~\citep{knapitsch2017tanks}, following the 3DGS
train/test protocol~\citep{kerbl20233d}. For Mip-NeRF~360, DL3DV, and LLFF, the input images are
downsampled by a factor of $8$ to approximately $500{\times}375$,
$479{\times}268$, and $504{\times}378$, respectively, and reconstructed at
$\times4$ the LR resolution. For Tanks\,\&\,Temples, images are downsampled by $\times4$ to approximately $245{\times}136$ and reconstructed at $\times4$ the LR resolution.

\paragraph{Baselines and metrics.}
We compare our method against Mip-Splatting~\citep{yu2024mip},
SRGS~\citep{feng2024srgs}, 3DSR~\citep{threedsr2025}, and
SplatSuRe~\citep{splatsure2025}. 
The baseline results are obtained by running the authors' official GitHub implementations. Specifically, we follow the official training settings and adopt the provided 3DGS backbone with 50K optimization iterations. The densification strategy and SR model configurations are consistent with the official implementation.
We additionally report results for 
3DGS+StableSR, which first independently
super-resolves the input views using StableSR~\citep{wang2024exploiting}
before performing 3DGS optimization. We evaluate reconstruction fidelity using PSNR and
SSIM. Perceptual quality is assessed using LPIPS~\citep{zhang2018unreasonable},
DISTS~\citep{ding2020dists}, DreamSim~\citep{fu2023dreamsim}, FID~\citep{heusel2017gans},
CMMD~\citep{jayasumana2024rethinking}, and
NIQE~\citep{mittal2013niqe}.

\paragraph{Implementation details.}
We use Lens-Base~\citep{chen2026lens} as the bridge SR teacher.
For each scene, we optimize 3DGS for 50K iterations, consisting of 30K iterations
for LR initialization followed by $K{=}4$ trajectory-distillation stages of
5K iterations each. We use the bridge schedule
$\{t_k\}_{k=1}^{K+1}=\{0,0.25,0.5,0.75,1\}$ and process groups of $G{=}4$ pose-nearest
views. The cross-view adapter is trained on the DL3DV-Benchmark.
For detail-aware splitting, we set $\kappa{=}1.6$ and
$\tau_{\mathrm{pd}}{=}0.005$. Additional training and implementation details
are provided in Appendix~\ref{sec:appendix_impl}.

\begin{table*}[!t]
\centering
\caption{Quantitative results on Mip-NeRF~360~\citep{barron2022mip}, DL3DV~\citep{ling2024dl3dv}, and LLFF~\citep{mildenhall2019llff} under the $\times8{\to}\times2$ setting. The best, second-best, and third-best results within each dataset are highlighted in \colorbox{cellred}{red}, \colorbox{cellorange}{orange}, and \colorbox{cellyellow}{yellow}, respectively.}
\label{tab:main_quantitative}
\fontsize{9pt}{10.5pt}\selectfont
\renewcommand{\arraystretch}{1.05}
\setlength{\tabcolsep}{2pt}
\begin{tabular*}{\linewidth}{@{\extracolsep{\fill}}clcccccccc@{}}
\toprule
Dataset
& Methods
& PSNR$\uparrow$
& SSIM$\uparrow$
& LPIPS$\downarrow$
& NIQE$\downarrow$
& DISTS$\downarrow$
& FID$\downarrow$
& DreamSim$\downarrow$
& CMMD$\downarrow$ \\
\midrule

\multirow{6}{*}{\textit{Mip-NeRF~360}}

& 3DGS+StableSR
& 24.25 & 0.6914 & 0.2624
& \cellcolor{cellyellow}5.106
& 0.1439 & 40.24 & 0.0260 & 0.2406 \\

& Mip-Splatting
& 25.97 & 0.7391 & 0.2635 & 5.824 & 0.1441
& \cellcolor{cellyellow}24.88
& \cellcolor{cellyellow}0.0160
& 0.1194 \\

& SRGS
& \cellcolor{cellred}26.68
& \cellcolor{cellred}0.7624
& \cellcolor{cellyellow}0.2302
& 5.265
& \cellcolor{cellyellow}0.1287
& 34.11 & 0.0195 & 0.1361 \\

& 3DSR
& 26.03 & 0.7380 & 0.2330
& 5.109
& \cellcolor{cellorange}0.1280
& \cellcolor{cellorange}23.53
& \cellcolor{cellorange}0.0152
& \cellcolor{cellorange}0.0866 \\

& SplatSuRe
& \cellcolor{cellyellow}26.31
& \cellcolor{cellyellow}0.7392
& \cellcolor{cellorange}0.2205
& \cellcolor{cellred}3.923
& 0.1385 & 29.99
& \cellcolor{cellyellow}0.0160
& \cellcolor{cellyellow}0.1156 \\

& \textbf{LBTD (Ours)}
& \cellcolor{cellorange}26.53
& \cellcolor{cellorange}0.7568
& \cellcolor{cellred}0.1939
& \cellcolor{cellorange}4.883
& \cellcolor{cellred}0.1083
& \cellcolor{cellred}20.07
& \cellcolor{cellred}0.0132
& \cellcolor{cellred}0.0518 \\

\midrule

\multirow{6}{*}{\textit{DL3DV}}

& 3DGS+StableSR
& 25.33 & 0.8231 & 0.1688 & 5.433 & 0.1203 & 21.77 & 0.0298 & 0.4596 \\

& Mip-Splatting
& \cellcolor{cellyellow}28.35
& 0.8638 & 0.1758 & 5.506 & 0.1171
& \cellcolor{cellorange}12.45
& \cellcolor{cellorange}0.0150
& \cellcolor{cellorange}0.1884 \\

& SRGS
& \cellcolor{cellorange}28.73
& \cellcolor{cellorange}0.8796
& 0.1406 & 5.476 & 0.1101 & 17.21 & 0.0207
& 0.2194 \\

& 3DSR
& 28.22
& \cellcolor{cellyellow}0.8662
& \cellcolor{cellorange}0.1378
& \cellcolor{cellorange}5.123
& \cellcolor{cellorange}0.1071
& \cellcolor{cellyellow}13.18
& \cellcolor{cellyellow}0.0162
& \cellcolor{cellyellow}0.2047 \\

& SplatSuRe
& 28.21 & 0.8554
& \cellcolor{cellyellow}0.1379
& \cellcolor{cellred}4.066
& \cellcolor{cellyellow}0.1092
& 15.73 & 0.0182 & 0.2279 \\

& \textbf{LBTD (Ours)}
& \cellcolor{cellred}29.11
& \cellcolor{cellred}0.8840
& \cellcolor{cellred}0.1224
& \cellcolor{cellyellow}5.207
& \cellcolor{cellred}0.0933
& \cellcolor{cellred}11.75
& \cellcolor{cellred}0.0140
& \cellcolor{cellred}0.1356 \\

\midrule

\multirow{6}{*}{\textit{LLFF}}
& 3DGS+StableSR
& 23.44 & 0.7450 & 0.2063 & 5.126 & 0.1408 & 31.63 & \cellcolor{cellyellow}0.0143 & 0.2756 \\

& Mip-Splatting
& \cellcolor{cellorange}24.44
& 0.7616 & 0.2527 & 5.870 & 0.1509
& \cellcolor{cellyellow}25.36
& \cellcolor{cellyellow}0.0143
& \cellcolor{cellyellow}0.1741 \\

& SRGS
& 24.01
& \cellcolor{cellred}0.7732
& \cellcolor{cellyellow}0.1850
& \cellcolor{cellyellow}4.946
& \cellcolor{cellorange}0.1240
& 36.72 & 0.0169 & 0.1952 \\

& 3DSR
& \cellcolor{cellyellow}24.35
& \cellcolor{cellyellow}0.7626
& \cellcolor{cellorange}0.1745
& \cellcolor{cellorange}4.789
& \cellcolor{cellyellow}0.1278
& \cellcolor{cellred}21.40
& \cellcolor{cellred}0.00851
& \cellcolor{cellred}0.0937 \\

& SplatSuRe
& 23.41 & 0.7436 & 0.1978
& \cellcolor{cellred}4.306
& 0.1281 & 34.10 & 0.0153 & 0.1860 \\

& \textbf{LBTD (Ours)}
& \cellcolor{cellred}24.66
& \cellcolor{cellorange}0.7730
& \cellcolor{cellred}0.1708
& 5.017
& \cellcolor{cellred}0.1194
& \cellcolor{cellorange}23.00
& \cellcolor{cellorange}0.00901
& \cellcolor{cellorange}0.1034 \\

\bottomrule
\end{tabular*}
\end{table*}

\subsection{Comparison with State-of-the-Art Methods}
\label{sec:sota_comparison}

Table~\ref{tab:main_quantitative} reports the quantitative results on
Mip-NeRF~360, DL3DV, and LLFF, while the results on Tanks\,\&\,Temples are
provided in Appendix Table~\ref{tab:tt}. Qualitative comparisons are shown in
Figs.~\ref{fig:qual_mip} and~\ref{fig:qual_dl3dv}. 
The numbers of Gaussians and the rendering speeds are reported in Appendix~\ref{sec:appendix_efficiency}.

\paragraph{Mip-NeRF~360.}
LBTD performs best in LPIPS, DISTS, FID, DreamSim, and CMMD, while ranking
second in PSNR, SSIM, and NIQE. Compared with 3DSR~\citep{threedsr2025},
LBTD improves all eight metrics, including a $0.50$\,dB gain in PSNR and
reductions in LPIPS from $0.2330$ to $0.1939$ and FID from $23.53$ to
$20.07$. As shown in Fig.~\ref{fig:qual_mip}, LBTD recovers finer textures
with fewer distorted or hallucinated details, particularly in regions containing
repetitive high-frequency patterns.

\begin{figure*}[!t]
\centering
\includegraphics[width=\textwidth]{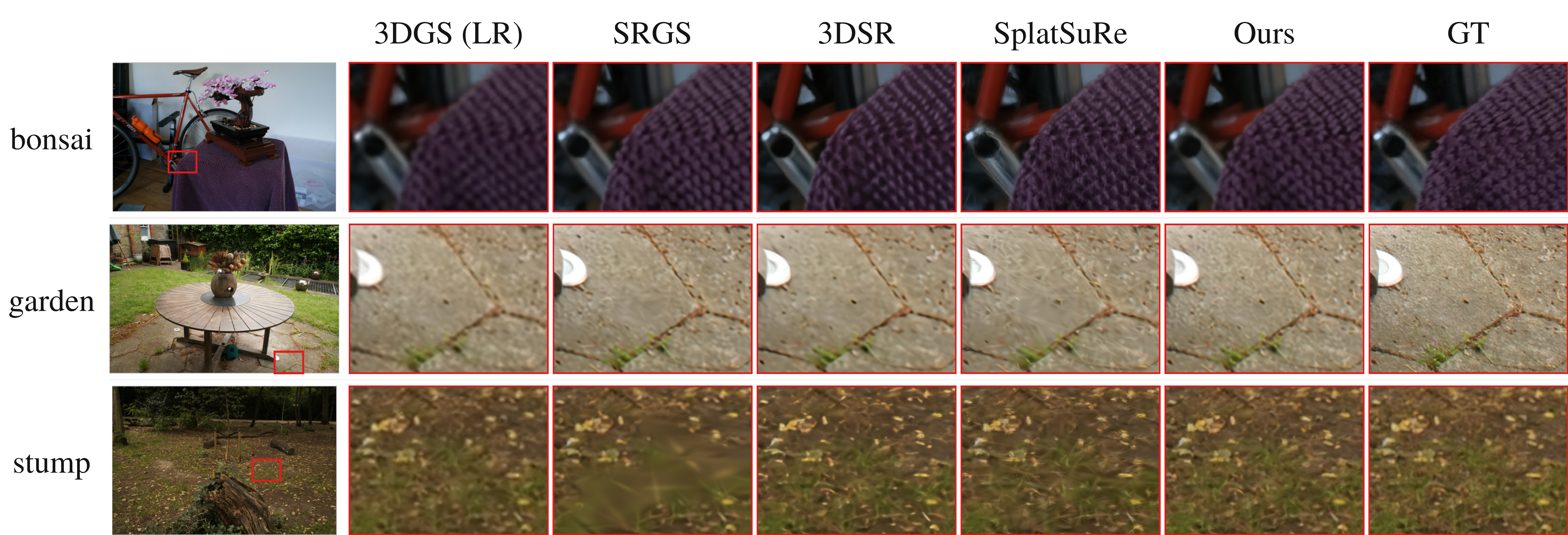}
\caption{Qualitative comparison on Mip-NeRF~360~\citep{barron2022mip} under the $\times8{\to}\times2$ setting.}
\label{fig:qual_mip}
\end{figure*}

\paragraph{DL3DV.}
LBTD achieves the best performance in seven of the eight metrics. Relative to
3DSR, it improves PSNR from $28.22$ to $29.11$ and SSIM from $0.8662$ to
$0.8840$, while reducing LPIPS from $0.1378$ to $0.1224$, DISTS from
$0.1071$ to $0.0933$, and FID from $13.18$ to $11.75$.
Although SplatSuRe~\citep{splatsure2025} achieves the best NIQE, LBTD
outperforms it on all remaining metrics. Fig.~\ref{fig:qual_dl3dv} further
shows that LBTD better preserves fine textures and structural boundaries
while suppressing inconsistent high-frequency details.

\begin{figure*}[!ht]
\centering
\includegraphics[width=\textwidth]{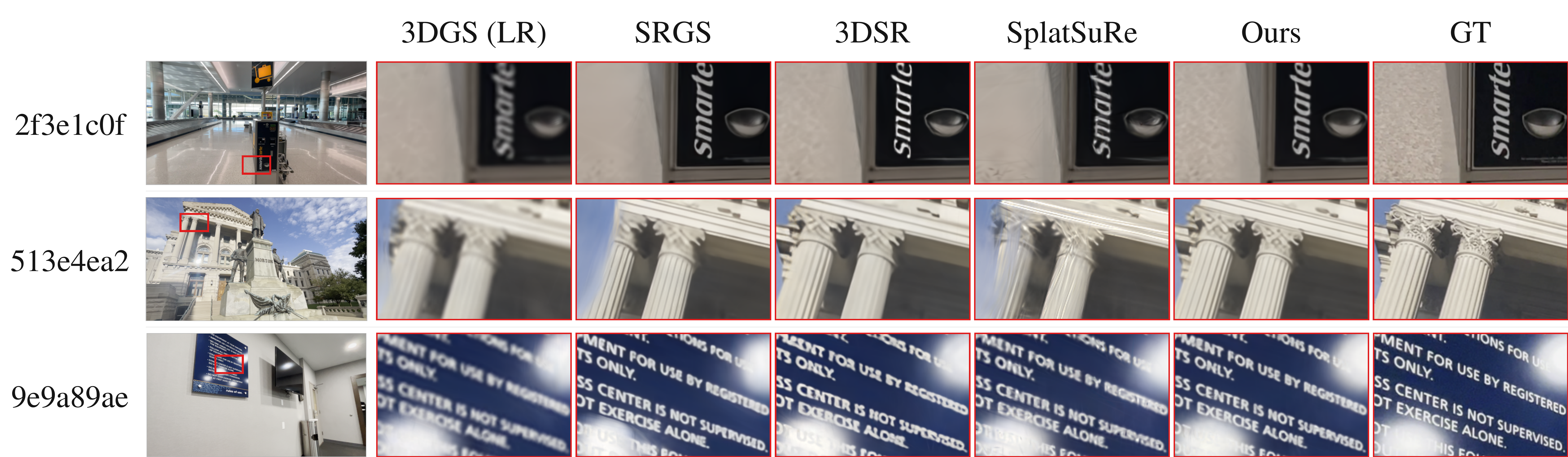}
\caption{Qualitative comparison on DL3DV
~\citep{ling2024dl3dv} under the $\times8{\to}\times2$ setting.}
\label{fig:qual_dl3dv}
\end{figure*}

\paragraph{LLFF.}
On the forward-facing LLFF dataset, LBTD achieves the best PSNR, LPIPS, and
DISTS and attains an SSIM of $0.7730$, comparable to the best result of
$0.7732$ achieved by SRGS~\citep{feng2024srgs}. Compared with 3DSR, LBTD improves
PSNR from $24.35$ to $24.66$ and reduces DISTS from $0.1278$ to $0.1194$. Additional qualitative
comparisons are provided in Appendix Fig.~\ref{fig:qual_llff}.

\subsection{Ablation study}

\begin{table}[]
\centering
\caption{Quantitative ablation studies on the Mip-NeRF~360
dataset~\citep{barron2022mip} under the $\times8{\to}\times2$ setting:
(a) multi-view latent bridge SR, (b) trajectory distillation, and
(c) detail-aware Gaussian splitting. The best result within each group
and column is highlighted in \textbf{bold}.}
\label{tab:ablation}
\fontsize{9pt}{10.5pt}\selectfont
\renewcommand{\arraystretch}{1.05}
\setlength{\tabcolsep}{2pt}
\begin{tabular*}{\linewidth}{
@{\extracolsep{\fill}}clcccccc@{}}
\toprule
& Variant
& PSNR$\uparrow$
& SSIM$\uparrow$
& LPIPS$\downarrow$
& NIQE$\downarrow$
& DISTS$\downarrow$
& FID$\downarrow$ \\
\midrule

\multirow[c]{3}{*}{(a)}
& LR Initialization Only
& 25.94
& 0.7390
& 0.2635
& 5.828
& 0.1442
& 24.67 \\

& Single-View Latent Bridge SR
& 26.52
& 0.7562
& 0.1980
& 5.039
& \textbf{0.1080}
& 20.22 \\

& Multi-View Latent Bridge SR (Ours)
& \textbf{26.53}
& \textbf{0.7568}
& \textbf{0.1939}
& \textbf{4.883}
& 0.1083
& \textbf{20.07} \\

\midrule

\multirow[c]{4}{*}{(b)}
& No trajectory distillation
& 26.37
& 0.7502
& 0.1990
& \textbf{4.739}
& 0.1151
& 20.63 \\

& Trajectory Distillation ($K{=}1$)
& 26.41
& 0.7532
& 0.2099
& 5.073
& 0.1137
& 21.03 \\

& Trajectory Distillation ($K{=}2$)
& 26.47
& 0.7551
& 0.2005
& 4.987
& 0.1094
& 20.78 \\

& Trajectory Distillation ($K{=}4$, Ours)
& \textbf{26.53}
& \textbf{0.7568}
& \textbf{0.1939}
& 4.883
& \textbf{0.1083}
& \textbf{20.07} \\

\midrule

\multirow[c]{2}{*}{(c)}
& Standard Splitting
& 26.51
& 0.7561
& 0.1947
& \textbf{4.856}
& 0.1088
& 20.71 \\

& Detail-Aware Gaussian Splitting (Ours)
& \textbf{26.53}
& \textbf{0.7568}
& \textbf{0.1939}
& 4.883
& \textbf{0.1083}
& \textbf{20.07} \\

\bottomrule
\end{tabular*}
\end{table}

\paragraph{Multi-view latent bridge SR.}
We first evaluate the contributions of the latent bridge SR prior and the
cross-view adapter in Table~\ref{tab:ablation}, with qualitative
comparisons provided in Appendix Fig.~\ref{fig:ablation_sr_adapter}.
Compared with LR initialization alone, introducing the single-view latent
bridge substantially improves reconstruction quality, increasing PSNR from
$25.94$ to $26.52$ while reducing LPIPS from $0.2635$ to $0.1980$ and DISTS from $0.1442$ to $0.1080$. Incorporating the cross-view adapter further improves NIQE from $5.039$ to $4.883$ and FID from $20.22$ to $20.07$. These results show that the bridge SR prior substantially improves
reconstruction quality over LR initialization alone, while the multi-view
model further improves the perceptual quality and consistency (Appendix~\ref{app:consistency_metrics}).

\paragraph{Trajectory distillation.}
Table~\ref{tab:ablation} studies the effect of progressively
distilling the bridge trajectory into 3DGS, with qualitative results shown in
Appendix Fig.~\ref{fig:ablation_trajectory}. Increasing the number of
distillation stages generally improves reconstruction quality, with $K{=}4$
achieving the best SSIM, LPIPS, DISTS, and FID in
Table~\ref{tab:ablation}(b).
The variant without trajectory distillation uses the same optimization steps but restarts 4-step bridge sampling from the original LR observations. 
Relative to this baseline,
trajectory distillation with $K{=}4$ improves PSNR from $26.37$ to $26.53$
while reducing 
FID from $20.63$ to
$20.07$. This
comparison verifies that the performance gain is not merely due to repeated SR guidance;
rather, it arises from continuously coupling bridge-state evolution with the
progressively refined 3D representation. 

\paragraph{Detail-aware Gaussian splitting.}
Finally, we evaluate the proposed detail-aware splitting strategy in
Table~\ref{tab:ablation}, with qualitative comparisons provided in
Appendix Fig.~\ref{fig:ablation_splitting}. Replacing standard Gaussian splitting with
our detail-aware strategy improves PSNR from $26.51$ to $26.53$ and reduces
FID from $20.71$ to $20.07$. These results suggest that directing Gaussian
refinement according to SR-specific gradient signals improves reconstruction quality over standard random splitting, particularly
in terms of the perceptual quality of the reconstructed scene.

\section{Conclusion}

In this paper, we address the problem of 3DGS super-resolution, which aims to synthesize high-frequency details from posed low-resolution (LR) observations. Existing generative priors are often poorly aligned with LR-initialized 3D optimization and may introduce cross-view inconsistencies. To overcome these limitations, we propose \emph{Latent Bridge Trajectory Distillation (LBTD)}, which couples an LR-anchored multi-view restoration trajectory with an evolving 3D representation. The proposed multi-view latent bridge directly transports LR observations toward the high-resolution (HR) domain while exchanging complementary information among pose-nearest views. Trajectory distillation maintains persistent bridge states across successive 3DGS optimization stages and feeds refined 3D renderings back into the restoration process. In addition, detail-aware Gaussian splitting allocates additional representational capacity to regions where SR supervision reveals missing structures. Experiments on four benchmarks show that LBTD outperforms 3DSR by $0.31$--$0.89$\,dB in PSNR while achieving consistent improvements in SSIM, LPIPS, and DISTS, all while using fewer Gaussians. Qualitative results further demonstrate that LBTD produces richer details and fewer structural distortions in HR novel-view rendering.

\subsection*{AI use statement}

Large language models were used solely as writing aids for grammar checking and language polishing.
Some illustrative assets in Fig.~\ref{fig:pipeline_overall}, including Gaussian ellipsoids and scene-representation icons, were generated using GPT Image 2. The overall diagram was manually designed and drawn by the authors in PowerPoint.

\bibliography{iclr2027_conference}
\bibliographystyle{iclr2027_conference}

\appendix
\newpage
\numberwithin{equation}{section}
\section{Appendix}
This appendix provides additional methodological details in
Appendix~\ref{sec:appendix_method}, implementation details in
Appendix~\ref{sec:appendix_impl}, supplementary experimental results in
Appendix~\ref{sec:appendix_results}, qualitative ablation studies in
Appendix~\ref{sec:appendix_ablation}, additional qualitative
comparisons in Appendix~\ref{sec:appendix_qualitative},
and further experiments and analysis in Appendix~\ref{sec:appendix_further_experiments}.

\section{Additional Method Details}
\label{sec:appendix_method}

We provide a detailed description of the multi-view latent bridge SR
model, trajectory distillation, and detail-aware Gaussian splitting,
supplementing Sec.~\ref{sec:lbtd}.
Additional training settings and
hyperparameters are provided separately in Appendix~\ref{sec:appendix_impl}.

\subsection{Multi-view Latent Bridge SR Model}
\label{sec:appendix_multi_view_bridge}

\paragraph{LR-to-HR latent bridge.}
Given an LR observation $I_v^{\mathrm{LR}}$, we
first bicubically upsample it to the target resolution and encode it as
the source endpoint:
\begin{equation}
    z_v^{\mathrm{src}}
    =E\!\left(\mathcal{F}_{\uparrow s}(I_v^{\mathrm{LR}})\right),
    \label{eq:appendix_source_endpoint}
\end{equation}
where $\mathcal{F}_{\uparrow s}(\cdot)$ denotes bicubic upsampling by a factor of $s$, and $E(\cdot)$ is the frozen VAE encoder.
During teacher training, the corresponding HR image defines the target
endpoint:
\begin{equation}
    z_v^{\mathrm{tgt}}=E(I_v^{\mathrm{HR}}).
    \label{eq:appendix_target_endpoint}
\end{equation}
Following latent bridge matching~\citep{chadebec2025lbm}, we construct an
intermediate bridge state for $t\in[0,1]$ as
\begin{equation}
    z_{t,v}=(1-t)z_v^{\mathrm{src}}+t z_v^{\mathrm{tgt}}
    +\eta\sqrt{t(1-t)}\,\epsilon, \quad \epsilon\sim\mathcal{N}(0,I),
    \label{eq:appendix_bridge_interpolation}
\end{equation}
where $\eta$ controls the bridge
stochasticity. The
perturbation vanishes at both endpoints, such that $t=0$ corresponds to the LR source and $t=1$ corresponds to the HR target.
Unlike conventional diffusion-based restoration, in which the generative state is initialized from Gaussian noise and the LR image is introduced primarily as a condition, the bridge starts directly from the encoded LR observation and transports its content toward the HR distribution.

Conditioned on the target
endpoint, the drift of the corresponding Brownian bridge is defined as follows:
\begin{equation}
    v^{*}(z_{t,v},t;z_v^{\mathrm{tgt}})
    =\frac{z_v^{\mathrm{tgt}}-z_{t,v}}{1-t} \qquad 0\leq t<1.
    \label{eq:appendix_target_drift}
\end{equation}

We instantiate the bridge velocity field using Lens~\citep{chen2026lens}, a pretrained text-to-image model consisting of a frozen autoencoder and a multimodal diffusion-Transformer backbone. Rather than fine-tuning the entire model, we insert low-rank adaptation (LoRA) modules~\citep{hu2022lora} into the Transformer and train these modules on generic 2D super-resolution data. Given the intermediate state $z_{t,v}$, the single-view bridge predicts $v_{\theta}(z_{t,v},t,c_v)$, where $\theta$ denotes the SR bridge parameters and $c_v$ denotes the semantic condition extracted from the LR observation.
Following SeeSR~\citep{wu2024seesr}, we use a degradation-aware prompt extractor
to extract semantic tags from $I_v^{\mathrm{LR}}$. These tags are inserted
into the fixed prompt ``a high-resolution, sharp, photorealistic
photograph of [tags]''. The resulting prompt is encoded as the semantic condition $c_v$ using GPT-OSS-20B~\citep{agarwal2025gpt}.

An important property of the bridge formulation is that the prediction at any intermediate state provides an estimate of the clean HR endpoint:
\begin{equation}
    \widehat z_v^{\mathrm{tgt}}
    =z_{t,v}+(1-t)v_{\theta}(z_{t,v},t,c_v).
    \label{eq:appendix_single_view_endpoint}
\end{equation}
The corresponding HR prediction is obtained by decoding the estimated target latent:
\begin{equation}
    \widehat I_v^{\mathrm{HR}}=D(\widehat z_v^{\mathrm{tgt}}),
    \label{eq:appendix_single_view_image}
\end{equation}
where $D$ denotes the frozen VAE decoder. 
We optimize the SR LoRA using the  bridge-matching loss,  together with an auxiliary perceptual loss on the decoded target estimate:
\begin{equation}
    \mathcal{L}_{\mathrm{SR}}=\mathcal{L}_{\mathrm{LBM}}
    +\lambda_p\mathcal{L}_{\mathrm{LPIPS}}
    \left(\widehat I_v^{\mathrm{HR}},I_v^{\mathrm{HR}}\right),
    \label{eq:appendix_sr_loss}
\end{equation}
We learn the Markovian drift $v_{\theta}(z_{t,v},t,c_v)$
by minimizing the bridge-matching loss:
\begin{equation}
    \mathcal{L}_{\mathrm{LBM}}
    =\mathbb{E}\!\left[
    \left\|v_{\theta}(z_{t,v},t,c_v)
    -\frac{z_v^{\mathrm{tgt}}-z_{t,v}}{1-t}\right\|_2^2
    \right].
    \label{eq:appendix_bridge_matching}
\end{equation}

This stage produces a single-view LR-to-HR latent bridge that preserves the image prior of the pretrained backbone while specializing it for image super-resolution.

\paragraph{Multi-view restoration.}
Although the single-view bridge provides an LR-anchored restoration process, it still predicts the restoration trajectory of each view independently. This is undesirable for 3D reconstruction because pose-nearest views usually observe overlapping scene content and therefore provide complementary evidence for resolving high-frequency details that are ambiguous in an individual LR image.

To incorporate such cross-view evidence directly into the restoration process, we extend the single-view bridge to a multi-view formulation. Given a group of $G$ pose-nearest views
\begin{equation}
    \mathcal{V}_g = \{v_1, v_2, \ldots, v_G\},
\end{equation}
their current bridge states are jointly processed:
\begin{equation}
    \mathbf{Z}_t^g=\{z_{t,u}\mid u\in\mathcal{V}_g\}.
    \label{eq:appendix_group_states}
\end{equation}

For a particular view $v$, we define its reference-view set as
\begin{equation}
    \mathcal{N}_g(v) = \mathcal{V}_g \setminus \{v\},
\end{equation}
and we denote the states of this reference-view set as
\begin{equation}
    \mathbf{Z}_{t,\mathcal{N}_g(v)}^g=\{z_{t,u}\mid u\in\mathcal{N}_g(v)\}.
    \label{eq:appendix_neighbor_states}
\end{equation}

The velocity prediction is then generalized from the single-view prediction to 
\begin{equation}
v_{\theta,\phi}^{\mathrm{MV}}(z_{t,v};\mathbf{Z}_{t,\mathcal{N}_g(v)}^g,t,c_v),
\label{eq:appendix_multi_view_velocity}
\end{equation}
where $\phi$ denotes the parameters of the proposed cross-view adapter. Accordingly, the multi-view-aware HR endpoint estimate is given by
\begin{equation}
    \widehat z_v^{\mathrm{tgt}}
    =z_{t,v}+(1-t)v_{\theta,\phi}^{\mathrm{MV}}
    \left(z_{t,v};\mathbf{Z}_{t,\mathcal{N}_g(v)}^g,t,c_v\right).
    \label{eq:appendix_multi_view_endpoint}
\end{equation}
Different from a conventional single-view bridge, the restoration of view $v$ is therefore conditioned not only on its own bridge state, but also on representations extracted from neighboring observations. As a result, ambiguous high-frequency details can be inferred jointly from multiple observations of the same scene content rather than independently for each view.

\paragraph{Cross-view adapter.}
We realize the multi-view interaction in Eq.~\eqref{eq:appendix_multi_view_velocity} using a gated cross-view adapter in the Transformer blocks. Let
\begin{equation}
    h_{\ell,v} \in \mathbb{R}^{L\times d},
\end{equation}
denote the $L$ image tokens of view $v$ entering the $\ell$-th Transformer block, where $d$ denotes the token dimension. The original Lens branch processes each view independently. In parallel, for each view $v$, we concatenate the token sequences of its reference-view set $\mathcal{N}_g(v)$ into a reference-token bank:
\begin{equation}
    H_{\ell,\mathcal{N}_g(v)}
    =\operatorname{Concat}
    \left(\{h_{\ell,u}\}_{u\in\mathcal{N}_g(v)}\right) \in \mathbb{R}^{(G-1)L\times d}.
    \label{eq:appendix_reference_tokens}
\end{equation}
The tokens of view $v$ then retrieve complementary information from the reference-token bank through multi-head cross-attention:
\begin{equation}
    a_{\ell,v}=\operatorname{CrossAttn}_{\ell}
    \left(h_{\ell,v},H_{\ell,\mathcal{N}_g(v)}\right),
    \label{eq:appendix_cross_attention}
\end{equation}
where the tokens of view $v$ provide the queries, while the reference-token  bank provides the keys and values. The resulting cross-view features are incorporated into the original single-view branch through a gated residual 
connection:
\begin{equation}
    h_{\ell,v}^{\mathrm{out}}
    =h_{\ell,v}^{\mathrm{base}}+\gamma_{\ell}a_{\ell,v},
    \label{eq:appendix_adapter_output}
\end{equation}
where $h_{\ell,v}^{\mathrm{base}}$ denotes the output of the original Lens  branch and $\gamma_{\ell}$ is a learnable scalar initialized to zero. This initialization ensures that the augmented block initially behaves identically to the pretrained single-view model, while allowing cross-view information to be gradually incorporated during training. The same operation is performed symmetrically for all $v\in\mathcal{V}_g$, such that each view preserves its own representation while selectively aggregating complementary information from neighboring observations.

Since pose-nearest views typically share substantial scene content, the cross-view adapter provides additional information for restoring high-quality details. Consequently, the high-frequency content is inferred jointly across related views, promoting more consistent pseudo-HR predictions before they are distilled into the shared 3D representation.

\paragraph{Training strategy.}
We train the proposed multi-view latent bridge SR model in two stages. First, we freeze the Lens backbone and VAE and optimize only the SR LoRA on generic 2D super-resolution data, which leads to a single-view LR-to-HR restoration prior. Second, we freeze both the pretrained backbone and the learned SR LoRA and optimize only the cross-view adapter on multi-view training data. This decoupled training strategy preserves the pretrained image prior while progressively specializing the model for image super-resolution and cross-view information exchange.

During 3D reconstruction, the complete multi-view latent bridge SR model is kept frozen and serves as the teacher for trajectory distillation. At each trajectory-distillation stage, it jointly processes the persistent bridge states of pose-nearest views and produces the corresponding multi-view-aware HR endpoint estimates. These predictions provide the stage-wise pseudo-HR supervision used to progressively optimize the 3D Gaussian representation, as described in Sec.~\ref{sec:appendix_trajectory}.

\subsection{Trajectory Distillation}
\label{sec:appendix_trajectory}
Although the proposed multi-view latent bridge model provides cross-view-aware HR predictions, using only its final SR output as supervision would reduce the teacher to a fixed pseudo-label generator and discard the progressive restoration knowledge encoded along the LR-to-HR transport process. We therefore propose \emph{trajectory distillation}, which couples a persistent bridge trajectory with successive stages of 3DGS optimization. Rather than independently restarting the SR process at each stage, we maintain one bridge state for every input view and progressively advance these states from the LR source endpoint toward the HR target endpoint. At each stage, the current bridge states produce clean HR endpoint estimates for supervising 3DGS; the optimized 3D representation is subsequently re-rendered and fed back into the bridge-state evolution. In this way, a single LR-to-HR restoration trajectory is threaded through the evolving 3D representation, allowing the SR guidance and the reconstructed scene to progressively refine each other.

\paragraph{Initialization and stage-wise distillation.} 
Before introducing generative HR supervision, we first initialize the Gaussian representation using only the observed LR images. Let
\begin{equation}
    \widetilde I_v^{\mathrm{LR}}
    =\mathcal{F}_{\uparrow s}(I_v^{\mathrm{LR}}),
    \label{eq:appendix_upsampled_lr}
\end{equation}
denote the LR observation bicubically upsampled to the target rendering 
resolution. The initial Gaussian representation $\mathcal{G}_0$ is optimized 
with
\begin{equation}
    \mathcal{L}_{\mathrm{init}}(\mathcal{G})
    =\frac{1}{\mathcal{V}}\sum_{v=1}^{\mathcal{V}}
    \mathcal{L}_{\mathrm{GS}}
    \left(\mathcal{R}(\mathcal{G},P_v),\widetilde I_v^{\mathrm{LR}}\right),
    \label{eq:appendix_initialization_loss}
\end{equation}
where $\mathcal{V}$ denotes the number of input views, and
$\mathcal{L}_{\mathrm{GS}}$ is the photometric loss defined
in Eq.~\eqref{eq:gsloss}. $\mathcal{R}(\mathcal{G},P_v)$ denotes the rendering of the Gaussian representation $\mathcal{G}$ from camera pose $P_v$. Minimizing this loss yields $\mathcal{G}_0$. This LR initialization establishes the scene geometry and appearance from the observed content before the missing high-frequency information is introduced by the SR teacher.

We then define an increasing bridge-time schedule
\begin{equation}
    0=t_1<t_2<\cdots<t_{K+1}=1,
    \label{eq:appendix_trajectory_schedule}
\end{equation}
where $K$ denotes the number of trajectory-distillation stages. At stage $k$, we denote the bridge state at time $t_k$
by $z_{k,v}$.
For every view 
$v$, we maintain a persistent bridge state initialized at the LR source 
endpoint, which is defined as follows:
\begin{equation}
    z_{1,v}=z_v^{\mathrm{src}}.
    \label{eq:appendix_initial_state}
\end{equation}
Different from independently restarting the bridge sampling process at every 3D optimization stage, the state $z_{k+1,v}$ is evolved from $z_{k,v}$ and retained for the subsequent stage. Hence, the $K$ stages collectively follow one persistent LR-to-HR restoration trajectory.

At the $k$-th trajectory-distillation stage, the multi-view latent
bridge teacher jointly processes the current states of a group of
pose-nearest views. The sampling step returns the updated bridge
state $z_{k+1,v}$ together with a clean HR endpoint estimate.
Following Eq.~\eqref{eq:appendix_multi_view_endpoint}, this estimate
is computed from the input state $z_{k,v}$ at time $t_k$:
\begin{equation}
    \widehat z_{k,v}^{\mathrm{HR}}
    =z_{k,v}+(1-t_k)v_{\theta,\phi}^{\mathrm{MV}}
    \left(z_{k,v};\mathbf{Z}_{t_k,\mathcal{N}_g(v)}^g,t_k,c_v\right).
    \label{eq:appendix_hr_endpoint}
\end{equation}
The estimated latent is then decoded into the stage-wise pseudo-HR target:
\begin{equation}
    \widehat I_{k,v}^{\mathrm{HR}}
    =D\!\left(\widehat z_{k,v}^{\mathrm{HR}}\right).
    \label{eq:appendix_hr_image}
\end{equation}

Importantly, $\widehat I_{k,v}^{\mathrm{HR}}$ is the teacher's estimate of the clean HR
endpoint from the current bridge state, rather than the intermediate bridge state itself. Each stage therefore supervises 3DGS with an HR endpoint
prediction, while the bridge states used to obtain these predictions
follow one persistent LR-to-HR trajectory.

The pseudo-HR predictions provide the missing high-frequency supervision, but the generated details should remain consistent with the captured LR scene. We therefore optimize 3DGS using both the stage-wise pseudo-HR targets and the 
original LR observations. The pseudo-HR loss is defined as 
\begin{equation}
    \mathcal{L}_{k,v}^{\mathrm{HR}}(\mathcal{G})
    =\mathcal{L}_{\mathrm{GS}}
    \left(\mathcal{R}(\mathcal{G},P_v),\widehat I_{k,v}^{\mathrm{HR}}\right),
    \label{eq:appendix_hr_supervision}
\end{equation}
and the LR-fidelity term is defined as
\begin{equation}
    \mathcal{L}_{k,v}^{\mathrm{LR}}(\mathcal{G})
    =\lambda_{\mathrm{LR}}\mathcal{L}_{\mathrm{GS}}
    \left(\mathcal{F}_{\downarrow s}
    \left(\mathcal{R}(\mathcal{G},P_v)\right),I_v^{\mathrm{LR}}\right),
    \label{eq:appendix_lr_supervision}
\end{equation}
where $\mathcal{F}_{\downarrow s}$ denotes anti-aliased downsampling by a 
factor of $s$, and $\lambda_{\mathrm{LR}}$ controls the LR-fidelity term. 

The per-view distillation loss is
\begin{equation}
    \mathcal{L}_{k,v}(\mathcal{G})
    =\mathcal{L}_{k,v}^{\mathrm{HR}}(\mathcal{G})
    +\mathcal{L}_{k,v}^{\mathrm{LR}}(\mathcal{G}),
    \label{eq:appendix_view_loss}
\end{equation}
and the scene-level loss can be written as
\begin{equation}
    \mathcal{L}_k(\mathcal{G})
    =\frac{1}{\mathcal{V}}\sum_{v=1}^{\mathcal{V}}\mathcal{L}_{k,v}(\mathcal{G}).
    \label{eq:appendix_scene_loss}
\end{equation}
The pseudo-HR term transfers the 
high-frequency restoration knowledge predicted by the bridge teacher, whereas the LR-fidelity term anchors the optimized scene to the actual LR
observations.
In 
particular, the LR-fidelity term discourages the generative prior from 
introducing appearance or geometric changes that are inconsistent with the 
captured scene.
Starting from $\mathcal{G}_{k-1}$, we minimize $\mathcal{L}_k(\mathcal{G})$
for a fixed number of iterations to obtain $\mathcal{G}_k$. 

\paragraph{3D-guided trajectory evolution.}
A defining component of trajectory distillation is that the optimized 3D scene
not only receives supervision from the bridge teacher, but also feeds its
current reconstruction back into the subsequent restoration trajectory.
After the $k$-th 3D optimization stage, we render the updated representation as
\begin{equation}
    R_{k,v}=\mathcal{R}(\mathcal{G}_k,P_v),
    \label{eq:appendix_rendering}
\end{equation}
and encode the rendering into the latent space with $E(R_{k,v})$. Recall that, under the increasing bridge-time convention, a target estimate
$\widehat z^{\mathrm{tgt}}$ associated with a state $z_{k,v}$ at
$t_k<1$ implies the velocity defined as follows:
\begin{equation}
    v^{*}(z_{k,v},t_k;\widehat z^{\mathrm{tgt}})
    =\frac{\widehat z^{\mathrm{tgt}}-z_{k,v}}{1-t_k}.
    \label{eq:appendix_velocity_from_endpoint}
\end{equation}
For sampling steps $2\leq k\leq K$, we use the encoded rendering
from the previous distillation stage as the target estimate
and define the bridge-state update velocity as follows:
\begin{equation}
    \widetilde v_{k,v}
    =\frac{E(R_{k-1,v})-z_{k,v}}{1-t_k}.
    \label{eq:appendix_feedback_velocity}
\end{equation}
The persistent bridge state is then updated from $t_k$ to $t_{k+1}$ using
\begin{equation}
    z_{k+1,v}=z_{k,v}+(t_{k+1}-t_k)\widetilde v_{k,v},
    \label{eq:appendix_bridge_state_update}
\end{equation}
or equivalently,
\begin{equation}
    z_{k+1,v}=z_{k,v}
    +(t_{k+1}-t_k)\frac{E(R_{k-1,v})-z_{k,v}}{1-t_k}.
    \label{eq:appendix_render_feedback}
\end{equation}

Eq.~\eqref{eq:appendix_bridge_state_update} has an intuitive
interpretation: the optimized 3D rendering is treated as the target content
currently supported by the shared scene representation, and the next bridge
state is updated toward this 3D-consistent content. The bridge trajectory is
therefore no longer determined solely by 2D predictions; its evolution is
progressively constrained by what can be coherently represented in 3D.

For the first update from $t_1$ to $t_2$, we use the velocity predicted
by the multi-view bridge teacher:
\begin{equation}
    z_{2,v}=z_{1,v}+(t_2-t_1)v_{\theta,\phi}^{\mathrm{MV}}
    \left(z_{1,v};\mathbf{Z}_{t_1,\mathcal{N}_g(v)}^g,t_1,c_v\right).
    \label{eq:appendix_first_state_update}
\end{equation}
From the second distillation stage onward, the persistent states are updated
using the 3D-guided rule in Eq.~\eqref{eq:appendix_bridge_state_update}. During trajectory distillation, we update the bridge states
deterministically without adding further noise. For $2\leq k\leq K$, the $k$-th stage can therefore be summarized as
the following recurrent process:
\begin{equation}
    \big(z_{k,v},R_{k-1,v}\big)
    \xrightarrow{\text{sampling}}
    \big(z_{k+1,v},\widehat I_{k,v}^{\mathrm{HR}}\big)
    \xrightarrow{\text{3D distillation}}
    \mathcal{G}_k
    \xrightarrow{\text{render}}
    R_{k,v}.
    \label{eq:appendix_trajectory_summary}
\end{equation}

Repeating this recursion over the stages threads a single persistent
LR-to-HR bridge trajectory through the evolving 3D representation. As the
bridge states progressively approach the HR endpoint, the teacher provides
restoration supervision from progressively later stages of the LR-to-HR
transport, while the reconstructed 3D scene feeds its cross-view-consistent
content back into the subsequent bridge states. Consequently, trajectory
distillation transfers not merely a fixed final SR result, but the progressive
restoration knowledge encoded along the entire bridge trajectory into 3DGS.
For $k<K$, the updated states are retained for the subsequent stage.
After the final stage, we use $\mathcal{G}_K$ for HR novel-view rendering.

\subsection{Detail-Aware Gaussian Splitting}
\label{sec:appendix_splitting}

Trajectory distillation progressively introduces high-frequency supervision
that is absent from the original LR observations. Effectively representing
these newly recovered details, however, requires not only optimizing the
attributes of the existing Gaussians but also allocating sufficient
representational capacity in the spatial directions where finer structures
are required. In standard 3DGS densification, once a large Gaussian is
selected for splitting, the positions of its children are randomly sampled
from the spatial distribution of the parent:
\begin{equation}
    \mu_i'\sim\mathcal{N}(\mu_i,\Sigma_i),
    \label{eq:appendix_standard_random_split}
\end{equation}
where $\mu_i$ and $\Sigma_i$ denote the mean and covariance of the
$i$-th Gaussian, respectively. Consequently, the actual refinement
direction is determined by the parent geometry and random sampling,
without explicitly considering where the SR supervision requires additional
fine-scale representation. We therefore introduce detail-aware Gaussian
splitting, which uses the discrepancy between pseudo-HR and LR
supervision to determine how each candidate Gaussian
should be refined.

\paragraph{Detail-specific splitting direction.}
During the $k$-th trajectory-distillation stage, the Gaussian representation
is jointly optimized using the pseudo-HR target and the original LR
observation. The two supervision terms for view $v$ are defined in
Eqs.~\eqref{eq:appendix_hr_supervision} and~\eqref{eq:appendix_lr_supervision}.
The LR term constrains scene content that is directly supported by the LR
observations, whereas the pseudo-HR term additionally introduces
high-frequency structures predicted by the SR teacher. We use their
positional gradients to guide the splitting direction.

For a candidate Gaussian $i$ visible at optimization iteration $n$, let
$g_{i,n}^{\mathrm{HR}}
    =\frac{\partial\mathcal{L}_{k,v}^{\mathrm{HR}}}{\partial\mu_i}$ and
$g_{i,n}^{\mathrm{LR}}
    =\frac{\partial\mathcal{L}_{k,v}^{\mathrm{LR}}}{\partial\mu_i}$ denote the positional gradients induced by the pseudo-HR and LR
supervision, respectively. Directly using $g_{i,n}^{\mathrm{HR}}$ would mix the 
high-frequency detail introduced by the SR teacher with structures that are 
already constrained by the LR observations. We instead remove from the pseudo-HR gradient its
projection onto the LR-fidelity gradient:
\begin{equation}
    q_{i,n}=g_{i,n}^{\mathrm{HR}}
    -\frac{\langle g_{i,n}^{\mathrm{HR}},g_{i,n}^{\mathrm{LR}}\rangle}
    {\|g_{i,n}^{\mathrm{LR}}\|_2^2}\,g_{i,n}^{\mathrm{LR}}.
    \label{eq:appendix_detail_gradient}
\end{equation}
This projection gives
\begin{equation}
    \langle q_{i,n},g_{i,n}^{\mathrm{LR}}\rangle=0,
    \label{eq:appendix_gradient_orthogonality}
\end{equation}
such that $q_{i,n}$ retains the component of the pseudo-HR positional
gradient orthogonal to the current LR-fidelity gradient. When $\|g_{i,n}^{\mathrm{LR}}\|_2^2\leq10^{-12}$,
we skip this projection and set $q_{i,n}=g_{i,n}^{\mathrm{HR}}$.
We refer to $q_{i,n}$ as a detail-specific gradient and use its
accumulated squared projections to guide splitting-axis selection.

The gradient observed at a single optimization iteration may be noisy and
view-dependent. We therefore aggregate the detail-specific gradients over the
optimization interval between two consecutive densification operations.
For Gaussian $i$, we accumulate their outer products as
\begin{equation}
    M_i=\sum_{n\in\mathcal{T}_i}q_{i,n}q_{i,n}^{\top}
    \in\mathbb{R}^{3\times3},
    \label{eq:appendix_gradient_accumulation}
\end{equation}
where $\mathcal{T}_i$ denotes the set of iterations during which Gaussian
$i$ is visible since the previous densification step. We reset $M_i$ to zero after each densification operation.

For an arbitrary unit direction $d$,
Eq.~\eqref{eq:appendix_gradient_accumulation} gives
\begin{equation}
    d^{\top}M_i d
    =\sum_{n\in\mathcal{T}_i}\langle d,q_{i,n}\rangle^2.
    \label{eq:appendix_directional_evidence}
\end{equation}
Hence, $d^{\top}M_i d$ measures the accumulated strength of the
detail-specific supervision along direction $d$. A large value indicates that 
the SR teacher repeatedly requests refinement along this direction.

Rather than introducing an arbitrary splitting direction, we evaluate
this directional signal along the three principal axes of the Gaussian. Let
\begin{equation}
    R_i
    =
    \begin{bmatrix}
        d_{i,1} &
        d_{i,2} &
        d_{i,3}
    \end{bmatrix}
\end{equation}
denote the rotation matrix of Gaussian $i$, where
$d_{i,1},d_{i,2},d_{i,3}$ are its principal axes. We determine the
splitting axis by
\begin{equation}
    j_i^{\star} = \underset{j\in\{1,2,3\}}
    {\operatorname{arg\,max}} \; d_{i,j}^{\top} M_i d_{i,j},
    \label{eq:appendix_detail_axis_selection}
\end{equation}
and define
\begin{equation}
    a_i=d_{i,j_i^{\star}}.
    \label{eq:appendix_split_axis}
\end{equation}

The selected axis therefore corresponds to the principal direction
receiving the strongest accumulated detail-specific supervision.
We use this signal to guide refinement of details that may not be
fully constrained by the LR observations.
When the total accumulated gradient energy is negligible, i.e., 
$\operatorname{tr}(M_i)\leq10^{-16}$, we use the longest principal
axis as the splitting direction, avoiding random direction selection.

\paragraph{Deterministic splitting.}
Given the selected direction $a_i$, we deterministically place two
child Gaussians symmetrically around the parent. Let $s_{i,a}$ denote
the scale of the parent Gaussian along $a_i$. The child centers are
defined as
\begin{equation}
    \mu_i^{\prime}=\mu_i\pm\beta s_{i,a}a_i,
    \label{eq:appendix_child_centers}
\end{equation}
where $\beta$ controls the displacement of the child Gaussians from the parent center.
Meanwhile, the scale along the selected direction is reduced as
\begin{equation}
    s_{i,a}^{\prime}=\frac{s_{i,a}}{\kappa},\qquad\kappa>1,
    \label{eq:appendix_child_scale}
\end{equation}
while the scales along the remaining two principal axes remain unchanged.

To preserve the parent variance along the splitting direction, we determine
the displacement factor $\beta$ from the shrinkage factor $\kappa$.
The variance of the equally weighted mixture of the two normalized
child Gaussians along $a_i$ is
\begin{equation}
    \frac{s_{i,a}^{2}}{\kappa^{2}}+\beta^{2}s_{i,a}^{2}.
    \label{eq:appendix_split_variance}
\end{equation}
Matching this quantity to the variance $s_{i,a}^{2}$ of the parent gives
\begin{equation}
    \kappa^{-2}+\beta^2=1,
    \label{eq:appendix_split_coupling}
\end{equation}
and therefore, we have
\begin{equation}
    \beta=\sqrt{1-\kappa^{-2}}.
    \label{eq:appendix_split_offset}
\end{equation}
This construction replaces one coarse Gaussian with two finer primitives
while preserving its variance along the selected direction.

We initialize both children with the same opacity $o_i^{\prime}$,
which should satisfy the condition: 
\begin{equation}
    (1-o_i^{\prime})^2=1-o_i.
    \label{eq:appendix_opacity_balance}
\end{equation}
Solving for the child opacity gives
\begin{equation}
    o_i^{\prime}=1-\sqrt{1-o_i}.
    \label{eq:appendix_child_opacity}
\end{equation}
The remaining attributes are inherited from the parent.
The child attributes are subsequently updated during 3DGS optimization.

Overall, the proposed splitting strategy preserves the standard
densification criterion for selecting candidate Gaussians, but replaces
the random placement of their children with a deterministic, detail-guided
refinement. The detail-specific gradient in
Eq.~\eqref{eq:appendix_detail_gradient} provides a signal for
identifying spatial refinements requested by the pseudo-HR supervision
that may not be fully constrained by the LR observations.
The accumulated matrix in
Eq.~\eqref{eq:appendix_gradient_accumulation} identifies the principal
axis along which this signal is strongest, and
Eqs.~\eqref{eq:appendix_child_centers}--\eqref{eq:appendix_child_opacity}
define the attributes of the resulting child Gaussians.
As a result, additional Gaussian capacity is allocated along
directions indicated by the accumulated SR supervision,
rather than being determined by random sampling.
The proposed strategy introduces no learnable parameters.

\section{Additional Implementation Details}
\label{sec:appendix_impl}

All experiments are conducted on NVIDIA A100 GPUs with 80\,GB memory.

\subsection{Multi-view Latent Bridge SR Model}

We build the bridge SR teacher on the 3.8B-parameter
Lens-Base model~\citep{chen2026lens}. For SR adaptation, we insert a
rank-32 LoRA into the query, key, value, attention output, and feed-forward
projections of all 48 Transformer blocks, resulting in approximately
80M trainable LoRA parameters. The cross-view adapter uses 8 attention
heads with a dimension of 64 per head in each block.

We first freeze the Lens backbone and VAE and optimize the SR LoRA on
generic 2D SR data. The SR LoRA is trained using $512{\times}512$ crops from
LSDIR~\citep{li2023lsdir}, DIV2K~\citep{agustsson2017ntire},
Flickr2K~\citep{lim2017enhanced}, DIV8K~\citep{gu2019div8k}, and
FFHQ~\citep{karras2019style}, with $\times4$ Real-ESRGAN
degradations~\citep{wang2021realesrgan} and a batch size of 4 images per GPU.
We set the bridge stochasticity to $\eta=5{\times}10^{-3}$, 
sample $t$ uniformly from $\{0,0.25,0.5,0.75\}$,
and use
$\lambda_p=10$ in Eq.~\eqref{eq:sr_training_loss}.

After SR adaptation, we freeze the Lens backbone and the learned SR LoRA
and train only the cross-view adapter on $512{\times}512$ crops from the
DL3DV-Benchmark~\citep{ling2024dl3dv}. We use 14 scenes for evaluation and the remaining scenes for cross-view adapter training. Evaluation results are reported in Table~\ref{tab:main_quantitative} and Figs.~\ref{fig:qual_dl3dv} and~\ref{fig:qual_dl3dv2}. We initialize the learnable scalar $\gamma_{\ell}$ in
Eq.~\eqref{eq:cross_view_adapter} to zero.
This initialization preserves the behavior of the single-view SR model
at the start of adapter training while allowing cross-view information
to be gradually incorporated during training. We train the cross-view adapter with a batch size
of one group per GPU, with $G=4$ views per group. We use AdamW with a learning rate of $5{\times}10^{-5}$
in both training stages. The SR LoRA and the cross-view adapter
are trained for $15{,}500$ and $30{,}000$ steps, respectively.

\subsection{3DGS Optimization}

During scene reconstruction, both the SR bridge parameters $\theta$ and
the cross-view adapter parameters $\phi$ remain frozen.
For each scene, we optimize the Gaussian representation for 50K
iterations, consisting of 30K iterations for LR initialization followed
by $K=4$ trajectory-distillation stages of 5K iterations each.
We use the bridge schedule
$\{t_k\}_{k=1}^{K+1}=\{0,0.25,0.5,0.75,1\}$
and process groups
of $G=4$ views.
We set $\lambda_{\mathrm{LR}}=1.0$ in
Eq.~\eqref{eq:trajectory_distillation_loss}.
For detail-aware Gaussian splitting, we set the shrinkage factor
to $\kappa=1.6$ and the size threshold to $\tau_{\mathrm{pd}}=0.005$.
The displacement factor $\beta$ is determined by
Eq.~\eqref{eq:appendix_split_offset}.

\paragraph{View grouping.}
For each scene, we construct the view groups once from the input
camera poses and reuse them throughout trajectory distillation.
For views $v$ and $u$, we define the pose distance as
\begin{equation}
    d(v,u)
    =
    w_{\mathrm{t}}\|\mathbf{c}_v-\mathbf{c}_u\|_2
    +
    w_{\mathrm{r}}\arccos\!\left(
        2\langle\mathbf{r}_v,\mathbf{r}_u\rangle^2-1
    \right),
    \label{eq:appendix_pose_distance}
\end{equation}
where $\mathbf{c}_v$ and $\mathbf{r}_v$ denote the camera center
and unit rotation quaternion, respectively.
The weights $w_{\mathrm{t}}$ and $w_{\mathrm{r}}$ control the
contributions of translation and rotation to the pose distance.
We set $w_{\mathrm{t}}=w_{\mathrm{r}}=1$.
For numerical stability, we clip the argument of $\arccos$ to $[-1,1]$.

At each step, we select the
unassigned view with the smallest index in the input camera list,
add up to $G-1$ nearest unassigned views to this view
according to $d(v,u)$,
and remove these views from the unassigned set.
We repeat this process until every view has been assigned to one group.
If the final group contains fewer than $G$ assigned views, we
complete its input by borrowing views from other groups as context.
Only predictions for the views assigned to that group are retained;
predictions for borrowed context views are discarded.

\section{Additional Experimental Results}
\label{sec:appendix_results}

\subsection{Results on Tanks\,\&\,Temples}
\label{sec:appendix_tanks}

\begin{figure*}[!t]
\centering
\includegraphics[width=\textwidth]{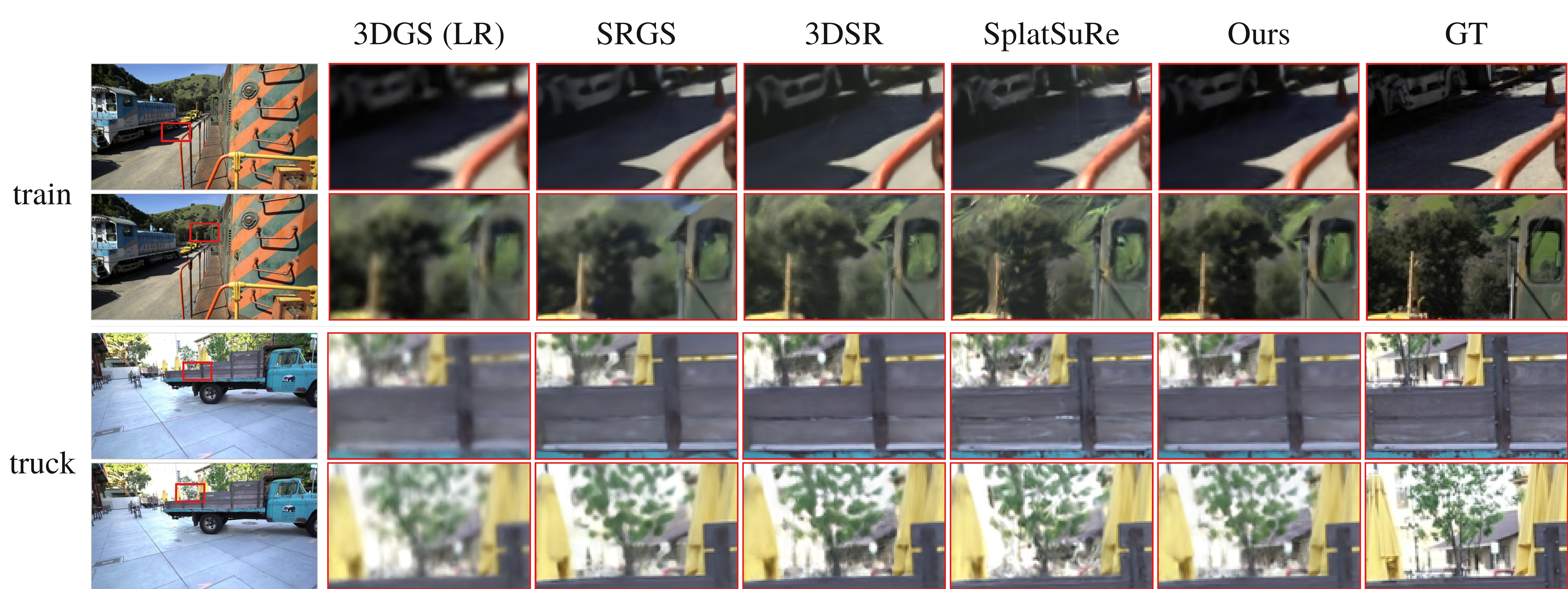}
\caption{Qualitative comparison on Tanks\,\&\,Temples
~\citep{knapitsch2017tanks} under the $\times4{\to}\times1$ setting.
LBTD recovers fine scene structures and coherent high-frequency details while
reducing distortions produced by competing SR-based methods.}
\label{fig:qual_tt}
\end{figure*}

Table~\ref{tab:tt} reports quantitative results on the
\emph{Truck} and \emph{Train} scenes of
Tanks\,\&\,Temples~\citep{knapitsch2017tanks} under the
$\times4{\to}\times1$ setting.
LBTD outperforms 3DSR across all eight metrics, improving PSNR from
$22.53$ to $22.94$ and reducing FID from $28.84$ to $21.52$.
Fig.~\ref{fig:qual_tt} provides the corresponding qualitative
comparisons. Since this evaluation contains only two scenes, we regard
these results as complementary evidence to the larger benchmarks.

\begin{table*}[!t]
\centering
\caption{Quantitative results on Tanks\,\&\,Temples~\citep{knapitsch2017tanks} under the $\times4{\to}\times1$ setting. The best, second-best, and third-best results are highlighted in \colorbox{cellred}{red}, \colorbox{cellorange}{orange}, and \colorbox{cellyellow}{yellow}, respectively.}
\label{tab:tt}
\fontsize{9pt}{10.5pt}\selectfont
\renewcommand{\arraystretch}{1.05}
\setlength{\tabcolsep}{2pt}
\begin{tabular*}{\linewidth}{@{\extracolsep{\fill}}lcccccccc@{}}
\toprule
Methods
& PSNR$\uparrow$
& SSIM$\uparrow$
& LPIPS$\downarrow$
& NIQE$\downarrow$
& DISTS$\downarrow$
& FID$\downarrow$
& DreamSim$\downarrow$
& CMMD$\downarrow$ \\
\midrule

3DGS~(LR)
& 21.51 & 0.6860 & 0.3893 & 6.548
& 0.2115 & 43.85 & 0.0579 & 1.160 \\

3DGS+StableSR
& 21.29 & 0.7136 & 0.2245
& \cellcolor{cellyellow}4.032
& 0.1401 & 35.28 & 0.0573
& \cellcolor{cellorange}1.023 \\

Mip-Splatting
& 22.28 & 0.7422 & 0.2764 & 4.681
& 0.1545 & 25.34
& \cellcolor{cellyellow}0.0405
& 1.162 \\

SRGS
& \cellcolor{cellred}22.95
& \cellcolor{cellred}0.7844
& \cellcolor{cellorange}0.1843
& 4.404
& \cellcolor{cellyellow}0.1271
& \cellcolor{cellyellow}25.16
& 0.0458 & 1.360 \\

3DSR
& 22.53 & 0.7520 & 0.2094 & 4.131
& 0.1395 & 28.84 & 0.0477 & 1.295 \\

SplatSuRe
& \cellcolor{cellyellow}22.88
& \cellcolor{cellyellow}0.7677
& \cellcolor{cellred}0.1613
& \cellcolor{cellred}3.390
& \cellcolor{cellred}0.1150
& \cellcolor{cellred}20.68
& \cellcolor{cellred}0.0350
& \cellcolor{cellyellow}1.096 \\

\textbf{LBTD (Ours)}
& \cellcolor{cellorange}22.94
& \cellcolor{cellorange}0.7712
& \cellcolor{cellyellow}0.1853
& \cellcolor{cellorange}4.017
& \cellcolor{cellorange}0.1235
& \cellcolor{cellorange}21.52
& \cellcolor{cellorange}0.0364
& \cellcolor{cellred}0.937 \\

\bottomrule
\end{tabular*}
\end{table*}

\subsection{Number of Gaussians and Rendering Speed}
\label{sec:appendix_efficiency}

\begin{table*}[!t]
\centering
\caption{Number of Gaussians compared with 3DSR~\citep{threedsr2025}. \#G denotes the average number of Gaussians per scene in millions. The lower count within each dataset is highlighted in \textbf{bold}.}
\label{tab:efficiency}
\fontsize{9pt}{10.5pt}\selectfont
\renewcommand{\arraystretch}{1.05}
\setlength{\tabcolsep}{2pt}
\begin{tabular*}{\linewidth}{@{\extracolsep{\fill}}lcc@{}}
\toprule
& 3DSR
& LBTD (Ours) \\
\cmidrule(lr){2-2}
\cmidrule(lr){3-3}
Dataset
& \#G~(M)$\downarrow$
& \#G~(M)$\downarrow$ \\
\midrule
Mip-NeRF~360
& 7.374
& \textbf{6.374} \\
DL3DV
& 2.183
& \textbf{1.805} \\
LLFF
& 2.047
& \textbf{1.572} \\
Tanks\,\&\,Temples
& 2.154
& \textbf{1.571} \\
\bottomrule
\end{tabular*}
\end{table*}
Table~\ref{tab:efficiency} summarizes the average number of
Gaussians per scene across all four datasets.
Compared with 3DSR~\citep{threedsr2025}, LBTD uses approximately
$13.6\%$--$27.1\%$ fewer Gaussians on average.
Tables~\ref{tab:efficiency_mipnerf360}
and~\ref{tab:efficiency_dl3dv} report the number of Gaussians and rendering
speed for individual scenes on Mip-NeRF~360~\citep{barron2022mip} and DL3DV~\citep{ling2024dl3dv}, respectively.
Compared with 3DSR~\citep{threedsr2025}, LBTD uses fewer Gaussians
in every evaluated scene of both datasets.
On Mip-NeRF~360, the average number of Gaussians decreases from
$7.374$M to $6.374$M, while the mean rendering speed increases from
$60.15$ to $68.08$ FPS.
On DL3DV, the average number of Gaussians decreases from
$2.183$M to $1.805$M, while the mean rendering speed increases from
$65.60$ to $69.51$ FPS.

\begin{table}[!t]
\centering
\caption{Number of Gaussians and rendering speed on
Mip-NeRF~360~\citep{barron2022mip} under the
$\times8{\to}\times2$ setting.
\#G denotes the number of Gaussians in millions, and FPS denotes
frames per second. The better result within each row and metric is highlighted in
\textbf{bold}.}
\label{tab:efficiency_mipnerf360}
\fontsize{9pt}{10.5pt}\selectfont
\renewcommand{\arraystretch}{1.05}
\setlength{\tabcolsep}{2pt}
\begin{tabular*}{\linewidth}{@{\extracolsep{\fill}}lcccc@{}}
\toprule
& \multicolumn{2}{c}{3DSR}
& \multicolumn{2}{c}{LBTD (Ours)} \\
\cmidrule(lr){2-3}
\cmidrule(lr){4-5}
Scene
& \#G~(M)$\downarrow$
& FPS$\uparrow$
& \#G~(M)$\downarrow$
& FPS$\uparrow$ \\
\midrule

bicycle
& 15.805 & 22.73
& \textbf{13.880} & \textbf{26.05} \\

bonsai
& 3.019 & 97.00
& \textbf{2.320} & \textbf{112.45} \\

counter
& 1.975 & 96.43
& \textbf{1.695} & \textbf{118.68} \\

flowers
& 8.440 & 36.07
& \textbf{6.975} & \textbf{41.25} \\

garden
& 7.144 & 35.57
& \textbf{6.453} & \textbf{37.60} \\

kitchen
& 2.556 & \textbf{98.37}
& \textbf{2.322} & 97.35 \\

room
& 2.913 & 90.85
& \textbf{2.436} & \textbf{107.94} \\

stump
& 12.303 & 33.96
& \textbf{10.186} & \textbf{38.06} \\

treehill
& 12.208 & 30.33
& \textbf{11.097} & \textbf{33.33} \\

\midrule
Mean
& 7.374 & 60.15
& \textbf{6.374} & \textbf{68.08} \\
\bottomrule
\end{tabular*}
\end{table}

\begin{table}[!t]
\centering
\caption{Number of Gaussians and rendering speed on
DL3DV~\citep{ling2024dl3dv} under the
$\times8{\to}\times2$ setting.
\#G denotes the number of Gaussians in millions, and FPS denotes
frames per second. The better result within each row and metric is highlighted in
\textbf{bold}.}
\label{tab:efficiency_dl3dv}
\fontsize{9pt}{10.5pt}\selectfont
\renewcommand{\arraystretch}{1.05}
\setlength{\tabcolsep}{2pt}
\begin{tabular*}{\linewidth}{@{\extracolsep{\fill}}lcccc@{}}
\toprule
& \multicolumn{2}{c}{3DSR}
& \multicolumn{2}{c}{LBTD (Ours)} \\
\cmidrule(lr){2-3}
\cmidrule(lr){4-5}
Scene
& \#G~(M)$\downarrow$
& FPS$\uparrow$
& \#G~(M)$\downarrow$
& FPS$\uparrow$ \\
\midrule

1da888bd
& 1.309 & 84.76
& \textbf{1.070} & \textbf{92.02} \\

26fd2335
& 2.032 & \textbf{60.12}
& \textbf{1.715} & 59.92 \\

280abf7b
& 1.283 & 84.33
& \textbf{1.113} & \textbf{86.39} \\

2f3e1c0f
& 2.599 & \textbf{52.42}
& \textbf{2.230} & 43.66 \\

484c0aca
& 1.084 & 78.62
& \textbf{0.899} & \textbf{87.12} \\

513e4ea2
& 2.733 & \textbf{56.46}
& \textbf{2.326} & 46.65 \\

5f0041e5
& 1.305 & 71.18
& \textbf{1.026} & \textbf{94.99} \\

946f49be
& 2.515 & 50.56
& \textbf{2.111} & \textbf{52.83} \\

9e9a89ae
& 2.014 & 84.91
& \textbf{1.602} & \textbf{94.29} \\

adf35184
& 1.300 & 69.62
& \textbf{1.025} & \textbf{74.54} \\

b5faa2a8
& 2.849 & 53.35
& \textbf{2.345} & \textbf{53.54} \\

b6d1134c
& 3.593 & 44.38
& \textbf{3.102} & \textbf{52.52} \\

e5684b32
& 3.084 & 67.16
& \textbf{2.484} & \textbf{73.37} \\

ec305787
& 2.867 & 60.57
& \textbf{2.220} & \textbf{61.26} \\

\midrule
Mean
& 2.183 & 65.60
& \textbf{1.805} & \textbf{69.51} \\
\bottomrule
\end{tabular*}
\end{table}

\subsection{Multi-view Consistency Evaluation}
\label{app:consistency_metrics}

We evaluate multi-view consistency at two levels: SR outputs
and final novel-view renderings, by measuring MEt3R~\citep{asim2025met3r} and $E_\mathrm{warp}$~\citep{lai2018learning}.

\paragraph{Consistency of SR outputs.}
Table~\ref{tab:sr_consistency_selected_dl3dv} compares the
multi-view consistency of SR outputs from StableSR and our
single-view and multi-view latent bridge SR models.
Compared with StableSR, the single-view model reduces MEt3R
from $0.5724$ to $0.5503$ and $E_\mathrm{warp}$ from
$4.582{\times}10^{-3}$ to $2.973{\times}10^{-3}$.
Adding the cross-view adapter further reduces these metrics to
$0.5403$ and $2.881{\times}10^{-3}$, respectively.
These results indicate that cross-view interaction further
improves the consistency of the restored views.

\begin{table*}[!t]
\centering
\caption{Multi-view consistency of SR outputs on
DL3DV-Benchmark~\citep{ling2024dl3dv}.
The best result for each metric is highlighted in \textbf{bold}.}
\label{tab:sr_consistency_selected_dl3dv}
\fontsize{9pt}{10.5pt}\selectfont
\renewcommand{\arraystretch}{1.05}
\setlength{\tabcolsep}{2pt}
\begin{tabular*}{\linewidth}{@{\extracolsep{\fill}}lcc@{}}
\toprule
Methods
& MEt3R$\downarrow$
& $E_\mathrm{warp}$ ($10^{-3}$)$\downarrow$ \\
\midrule
StableSR
& 0.5724
& 4.582 \\

Single-View Latent Bridge SR
& 0.5503
& 2.973 \\

Multi-View Latent Bridge SR (Ours)
& \textbf{0.5403}
& \textbf{2.881} \\

\bottomrule
\end{tabular*}
\end{table*}

\paragraph{Consistency of novel-view outputs.}
Table~\ref{tab:render_consistency_dl3dv} compares LBTD with
StableSR applied to 3DGS renderings and with 3DSR.
LBTD achieves lower MEt3R and $E_\mathrm{warp}$ than both methods,
indicating improved consistency across novel-view renderings.

\begin{table*}[!t]
\centering
\caption{Multi-view consistency of novel-view renderings on
DL3DV-Benchmark~\citep{ling2024dl3dv}.
StableSR is applied independently to the renderings of a
3DGS model trained on LR images.
The best result for each metric is highlighted in \textbf{bold}.}
\label{tab:render_consistency_dl3dv}
\fontsize{9pt}{10.5pt}\selectfont
\renewcommand{\arraystretch}{1.05}
\setlength{\tabcolsep}{2pt}
\begin{tabular*}{\linewidth}{@{\extracolsep{\fill}}lcc@{}}
\toprule
Methods
& MEt3R$\downarrow$
& $E_\mathrm{warp}$ ($10^{-3}$)$\downarrow$ \\
\midrule

StableSR on 3DGS renders
& 0.6167
& 26.06 \\

3DSR
& 0.5979
& 22.03 \\

\textbf{LBTD (Ours)}
& \textbf{0.5969}
& \textbf{20.59} \\

\bottomrule
\end{tabular*}
\end{table*}

\subsection{SR Models and Trajectory Distillation}
\label{sec:appendix_sr_td}

\begin{figure}[!t]
\centering
\includegraphics[width=\linewidth]{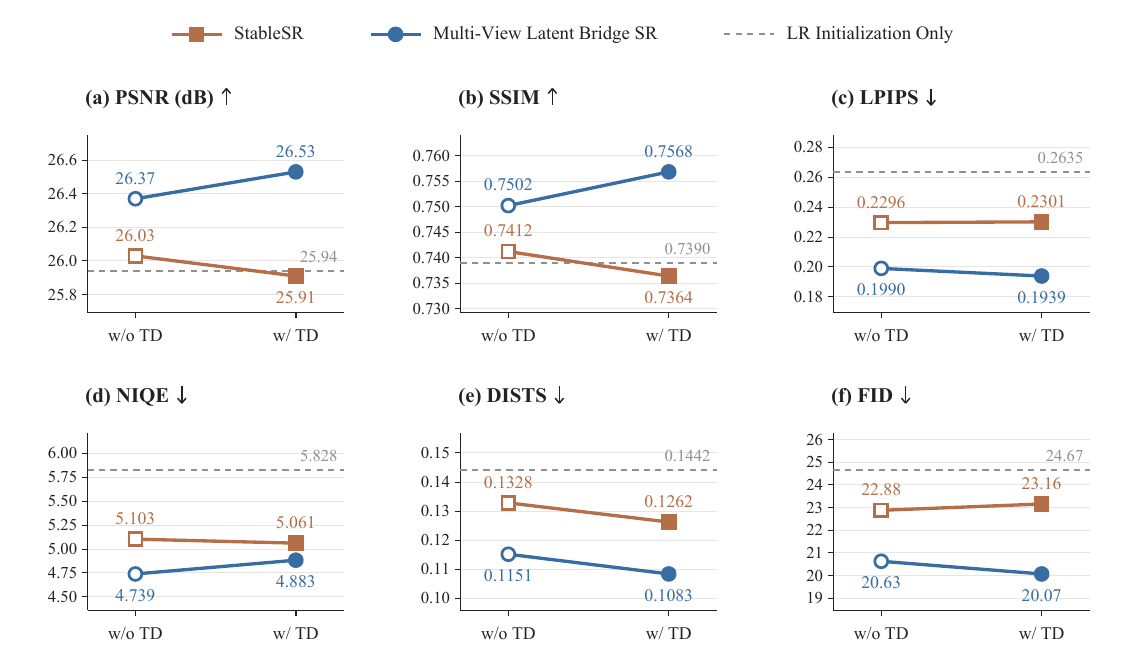}
\caption{Quantitative comparison of SR configurations and trajectory
distillation on Mip-NeRF~360~\citep{barron2022mip}.
TD denotes trajectory distillation. Hollow and filled markers indicate
results without and with TD, respectively.}
\label{fig:sr_td_ablation}
\end{figure}

Fig.~\ref{fig:sr_td_ablation}
compares StableSR and the multi-view
latent bridge SR model with and without trajectory distillation.
For StableSR, trajectory distillation improves NIQE and DISTS,
but worsens the other four metrics.
For the multi-view latent bridge SR model, trajectory distillation
increases PSNR from $26.37$ to $26.53$ and reduces LPIPS from
$0.1990$ to $0.1939$ and FID from $20.63$ to $20.07$.
Unlike conventional diffusion-based restoration, in which the
generative state is initialized from Gaussian noise and the LR
image is introduced primarily as a condition, the bridge starts
directly from the encoded LR observation and transports its
content toward the HR distribution.
These results support our motivation for an LR-anchored,
multi-view restoration trajectory that co-evolves with the
3D representation.

\subsection{Additional Ablation Studies on Trajectory Distillation}
\label{sec:appendix_trajectory_controls}

Table~\ref{tab:trajectory_controls} compares configurations
that differ in the initial bridge source, the source of the
sampling state in later stages, the number of SR sampling
steps per stage, and rendering feedback. We use the same frozen multi-view latent bridge SR
model and cross-view adapter.
These experiments complement the SR-model comparison in
Appendix~\ref{sec:appendix_sr_td}.
We evaluate on the Mip-NeRF~360
dataset~\citep{barron2022mip} under the
$\times8{\to}\times2$ setting.
All variants use the same Gaussian initialization, losses,
optimizer, and 4-stage optimization schedule, with 5K
Gaussian updates per stage and the same detail-aware splitting.
The results of variant (b) and LBTD are reused from
Table~\ref{tab:ablation}(b).
In Table~\ref{tab:trajectory_controls}, Initial Source refers to the source used to
construct the first bridge state.
Later-stage State Source specifies whether subsequent stages
restart from LR observations or continue from the bridge state
retained from the preceding stage.
Rendering Feedback indicates whether encoded 3D renderings
are used as target estimates for bridge-state updates.

Variant (a) performs complete four-step bridge sampling once
from the LR observations and uses the final pseudo-HR targets
throughout all Gaussian-optimization stages.
Variant (b) corresponds to ``No trajectory distillation''
in Table~\ref{tab:ablation}(b).
At each stage, it restarts complete 4-step bridge sampling
from the original LR observations, and the clean HR prediction supervises the
subsequent 5K Gaussian updates. 
The scene is rendered at each stage of the bridge trajectory and the rendering is used to update the bridge state, including
the first sampling step of the first stage. The bridge state is
discarded before the next stage.
Variant (c) retains the persistent bridge trajectory and
stage-wise pseudo-HR supervision, but
without rendering feedback.
Variant (d) retains the persistent trajectory and rendering
feedback of LBTD, but initializes the bridge state from the rendering of the LR-initialized 3DGS
representation.

\begin{table}[!htbp]
\centering
\caption{Additional ablation studies on trajectory distillation on the
Mip-NeRF~360 dataset~\citep{barron2022mip} under the
$\times8{\to}\times2$ setting.
The best result for each metric is highlighted in \textbf{bold}.}
\label{tab:trajectory_controls}
\fontsize{9pt}{10.5pt}\selectfont
\renewcommand{\arraystretch}{1.05}
\setlength{\tabcolsep}{1.5pt}

\begin{tabular*}{\linewidth}{
@{\extracolsep{\fill}}ccccc|cccccc@{}}
\toprule
Variant
& \begin{tabular}[c]{@{}c@{}}
  Initial\\Source
  \end{tabular}
& \begin{tabular}[c]{@{}c@{}}
  Later-stage\\State Source
  \end{tabular}
& \begin{tabular}[c]{@{}c@{}}
  SR Steps\\per Stage
  \end{tabular}
& \begin{tabular}[c]{@{}c@{}}
  Rendering\\Feedback
  \end{tabular}
& PSNR$\uparrow$
& SSIM$\uparrow$
& LPIPS$\downarrow$
& NIQE$\downarrow$
& DISTS$\downarrow$
& FID$\downarrow$ \\
\midrule

(a)
& LR & -- & $(4,0,0,0)$ & w/o
& 26.41
& 0.7520
& \textbf{0.1910}
& 4.792
& \textbf{0.1051}
& 20.38 \\

(b)
& LR & LR & $(4,4,4,4)$ & w/
& 26.37
& 0.7502
& 0.1990
& 4.739
& 0.1151
& 20.63 \\

\midrule

(c)
& LR & Retained state & $(1,1,1,1)$ & w/o
& 26.43
& 0.7526
& 0.1918
& 4.817
& 0.1055
& 20.58 \\

(d)
& Render & Retained state & $(1,1,1,1)$ & w/
& 23.96
& 0.6548
& 0.2449
& \textbf{3.594}
& 0.1761
& 23.95 \\

\textbf{LBTD (Ours)}
& LR & Retained state & $(1,1,1,1)$ & w/
& \textbf{26.53}
& \textbf{0.7568}
& 0.1939
& 4.883
& 0.1083
& \textbf{20.07} \\

\bottomrule
\end{tabular*}
\end{table}

\paragraph{Results and analysis.}
Table~\ref{tab:trajectory_controls} shows that LBTD achieves
the best PSNR, SSIM, and FID among the evaluated variants.
Compared with variant (a), LBTD improves PSNR from
$26.41$ to $26.53$ and reduces FID from $20.38$ to $20.07$.
Variant (c) slightly improves PSNR and SSIM over variant (a).
Adding rendering feedback to variant (c) further increases
PSNR from $26.43$ to $26.53$ and SSIM from $0.7526$ to
$0.7568$, while reducing FID from $20.58$ to $20.07$.
The comparison between variant (c) and LBTD shows
improved reconstruction fidelity and FID with rendering
feedback.
Compared with variant (b), LBTD improves five of the six
reported metrics.
Variant (d) reduces PSNR from $26.53$ to $23.96$ and
increases FID from $20.07$ to $23.95$ compared with LBTD.
This comparison supports using the observed LR images
as the initial source for the bridge.

\section{Qualitative Ablation Studies}
\label{sec:appendix_ablation}

We provide qualitative comparisons for the three components evaluated
in Table~\ref{tab:ablation}: multi-view latent bridge SR, trajectory
distillation, and detail-aware Gaussian splitting.
All comparisons use Mip-NeRF~360 under the
$\times8{\to}\times2$ setting.

\begin{figure*}[!htbp]
\centering
\includegraphics[width=\textwidth]{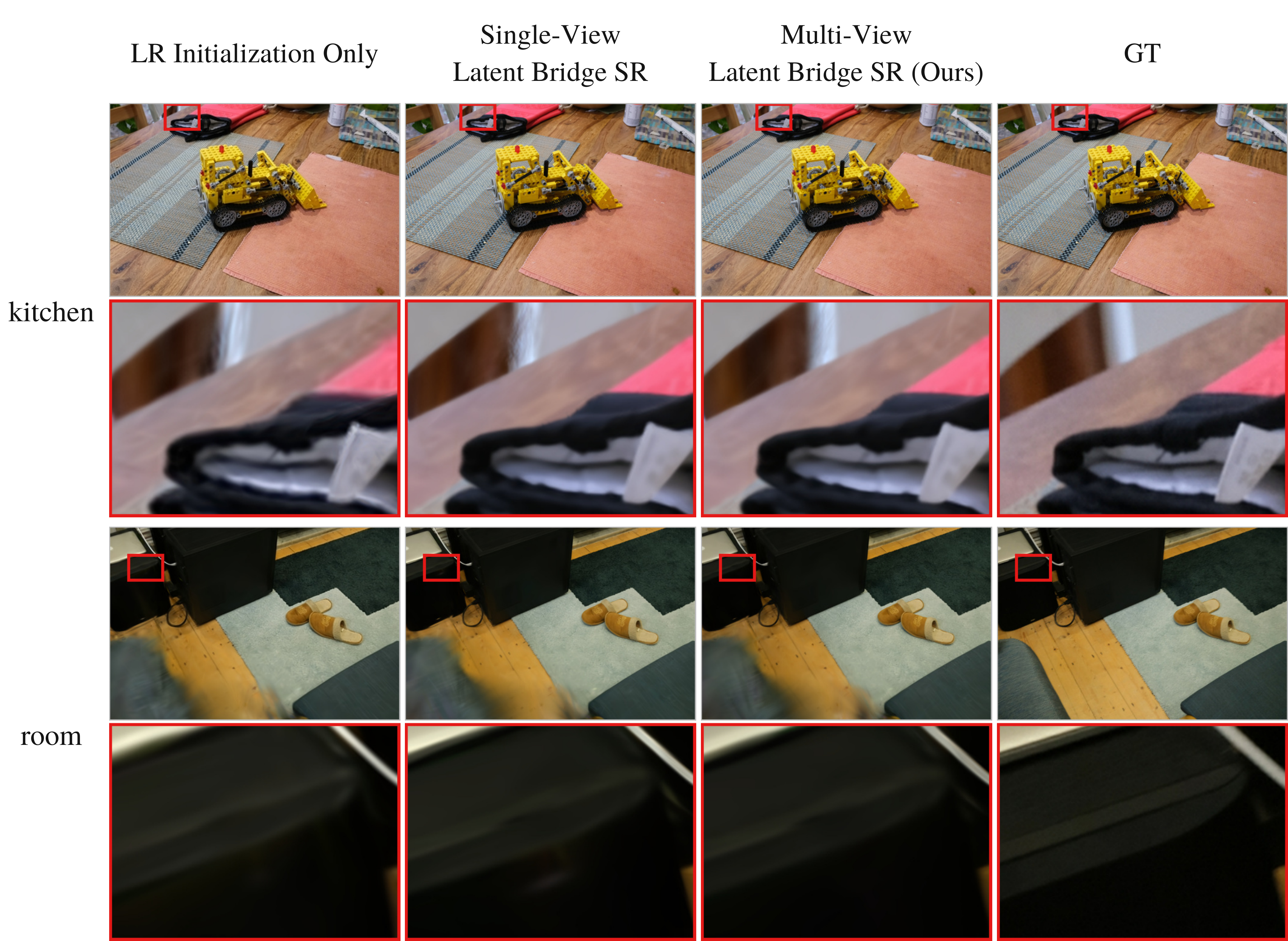}
\caption{Qualitative ablation study of multi-view latent bridge SR on
Mip-NeRF~360~\citep{barron2022mip} under the
$\times8{\to}\times2$ setting.
From left to right, we show LR initialization only, single-view latent
bridge SR, multi-view latent bridge SR (Ours), and the ground truth (GT).}
\label{fig:ablation_sr_adapter}
\end{figure*}

\paragraph{Multi-view latent bridge SR.}
Fig.~\ref{fig:ablation_sr_adapter} complements
Table~\ref{tab:ablation}(a).
We compare LR initialization only, single-view latent bridge SR, and
multi-view latent bridge SR with the cross-view adapter.
The qualitative results show the effect of introducing the SR prior and
cross-view interaction on the reconstructed image details.

\begin{figure*}[!htbp]
\centering
\includegraphics[width=\textwidth]{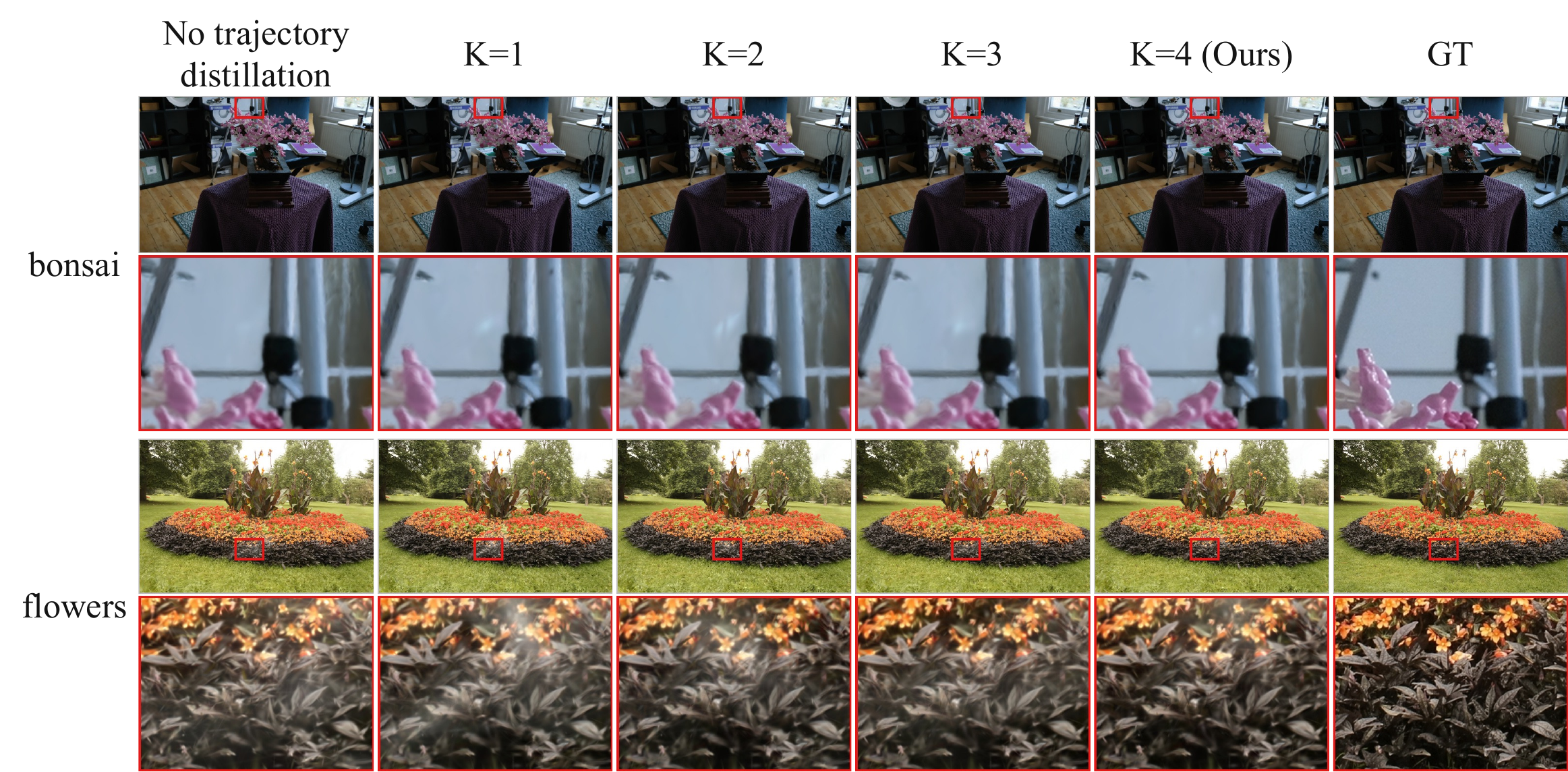}
\caption{Qualitative ablation study of trajectory distillation on
Mip-NeRF~360~\citep{barron2022mip} under the
$\times8{\to}\times2$ setting.
From left to right, we show the variant without trajectory distillation,
variants with $K=1$, $K=2$, $K=3$, and $K=4$ (Ours), and the ground
truth (GT).}
\label{fig:ablation_trajectory}
\end{figure*}

\paragraph{Trajectory distillation.}
Fig.~\ref{fig:ablation_trajectory} complements
Table~\ref{tab:ablation}(b) by comparing the variant without trajectory
distillation and variants with different numbers of distillation stages.
The variant without trajectory distillation uses the same total number
of Gaussian-optimization steps as our full configuration, but performs
four-step sampling from the original LR observations at each
stage without retaining the bridge state.

\begin{figure*}[!htbp]
\centering
\includegraphics[width=\textwidth]{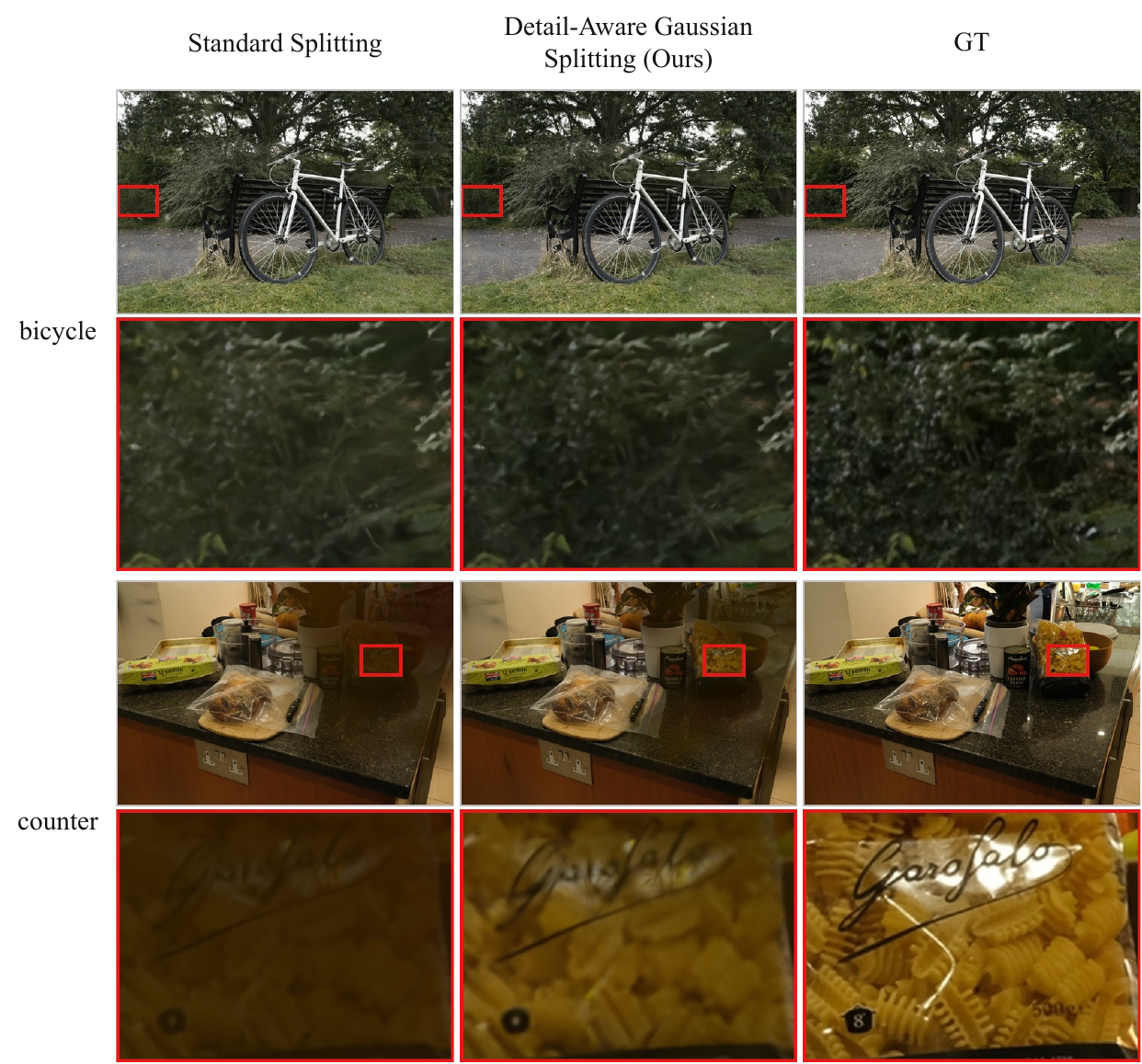}
\caption{Qualitative ablation study of detail-aware Gaussian splitting on
Mip-NeRF~360~\citep{barron2022mip} under the
$\times8{\to}\times2$ setting.
From left to right, we show standard splitting, detail-aware Gaussian
splitting (Ours), and the ground truth (GT).}
\label{fig:ablation_splitting}
\end{figure*}

\paragraph{Detail-aware Gaussian splitting.}
Fig.~\ref{fig:ablation_splitting} complements
Table~\ref{tab:ablation}(c).
We compare standard splitting with the proposed detail-aware Gaussian
splitting to examine their effects on the recovered fine details.
The qualitative results show our method recovers finer details
on the packaging in the Counter scene.

\section{Additional Qualitative Comparisons}
\label{sec:appendix_qualitative}

\begin{figure*}[!t]
\centering
\includegraphics[width=\textwidth]
{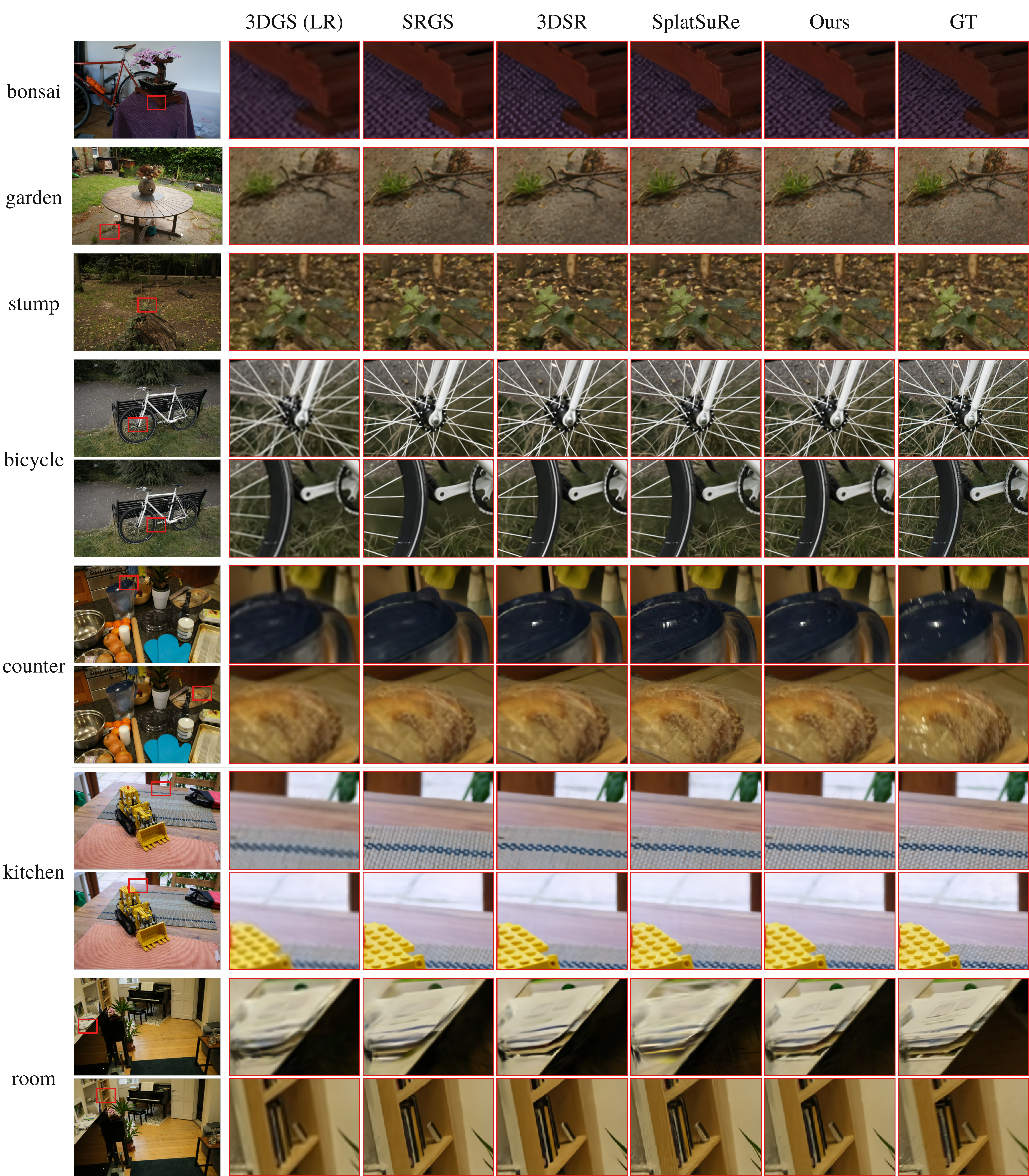}
\caption{Additional qualitative comparison on
Mip-NeRF~360~\citep{barron2022mip} under the
$\times8{\to}\times2$ setting.}
\label{fig:qual_mip2}
\end{figure*}

\begin{figure*}[!t]
\centering
\includegraphics[width=\textwidth]
{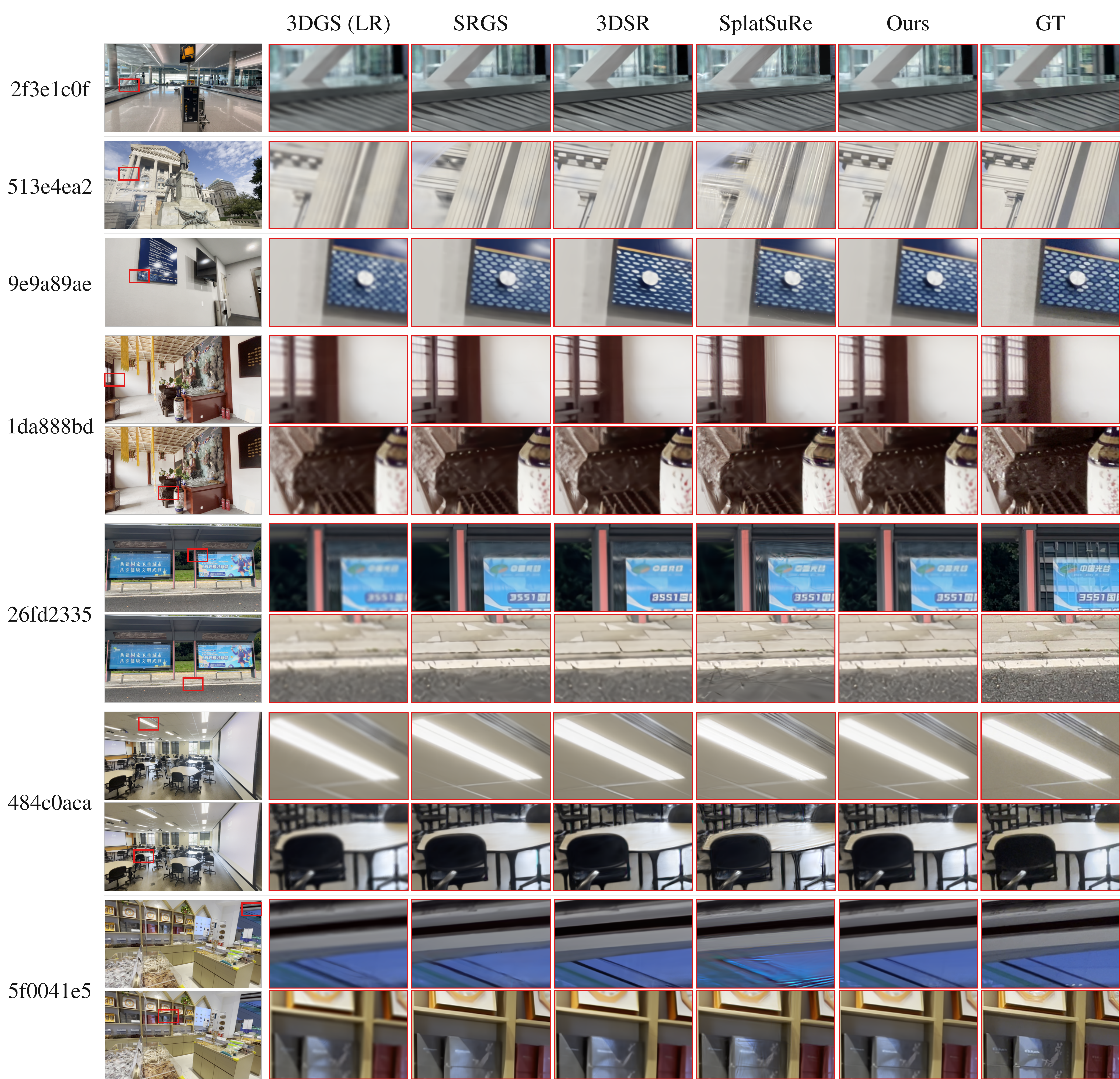}
\caption{Additional qualitative comparison on
DL3DV~\citep{ling2024dl3dv} under the
$\times8{\to}\times2$ setting.}
\label{fig:qual_dl3dv2}
\end{figure*}

Figs.~\ref{fig:qual_mip2} and~\ref{fig:qual_dl3dv2} provide additional
qualitative comparisons on Mip-NeRF~360 and DL3DV, supplementing
Figs.~\ref{fig:qual_mip} and~\ref{fig:qual_dl3dv} in the main paper.
Fig.~\ref{fig:qual_llff} presents qualitative comparisons on LLFF.
We compare our method with 3DGS~(LR)~\citep{kerbl20233d},
SRGS~\citep{feng2024srgs}, 3DSR~\citep{threedsr2025}, and
SplatSuRe~\citep{splatsure2025}.

\section{Further Experiments and Analysis}
\label{sec:appendix_further_experiments}

\subsection{Bridge-Based and Noise-Initialized SR Models}
\label{sec:appendix_bridge_noise}

We compare bridge-based and noise-initialized SR models using the same pretrained Lens backbone, training data, and optimization budget. The bridge-based model starts from the encoded LR image, whereas the noise-initialized model starts from Gaussian noise and receives the LR latent as conditioning through an additional trainable input projection. We evaluate direct super-resolution on LR views from Mip-NeRF~360, without subsequent 3DGS optimization.

\begin{table}[!htbp]
\centering
\caption{Bridge-based and noise-initialized restoration on the Mip-NeRF~360 dataset~\citep{barron2022mip}. The best result for each metric is highlighted in \textbf{bold}.}
\label{tab:bridge_noise_direct_sr}
\fontsize{9pt}{10.5pt}\selectfont
\renewcommand{\arraystretch}{1.05}
\setlength{\tabcolsep}{2pt}
\begin{tabular*}{\linewidth}{@{\extracolsep{\fill}}lcccccc@{}}
\toprule
Method & PSNR$\uparrow$ & SSIM$\uparrow$ & LPIPS$\downarrow$ & NIQE$\downarrow$ & DISTS$\downarrow$ & FID$\downarrow$ \\
\midrule
Noise-initialized & 27.07 & 0.7411 & 0.2507 & 6.472 & 0.1818 & 15.08 \\
\textbf{Bridge-based} & \textbf{29.09} & \textbf{0.8531} & \textbf{0.1756} & \textbf{6.155} & \textbf{0.0899} & \textbf{6.51} \\
\bottomrule
\end{tabular*}
\end{table}

Table~\ref{tab:bridge_noise_direct_sr} shows that the bridge-based model performs better on all six metrics. These results support the benefit of using the LR observation as the starting point for restoration. Because the LR image already contains the scene content and coarse structure, restoration can build on this information and focus on recovering missing details.

\subsection{Progressive Component Ablations Across Random Seeds}
\label{sec:appendix_progressive_ablation}

Starting from 3DSR, we first replace its SR model with our single-view Lens-based SR model, then progressively add the cross-view adapter, trajectory distillation, and detail-aware splitting. As we add these components, we keep the Lens backbone, 3DGS backbone, and number of GS optimization iterations unchanged. We repeat per-scene optimization for each configuration using three random seeds on Mip-NeRF~360~\citep{barron2022mip} and Tanks\,\&\,Temples~\citep{knapitsch2017tanks}. Tables~\ref{tab:progressive_mip_seeds} and~\ref{tab:progressive_tt_seeds} report the mean and standard deviation across seeds. 

\begin{table}[!htbp]
\centering
\caption{Quantitative ablation studies on the Mip-NeRF~360 dataset~\citep{barron2022mip}. We report the mean $\pm$ standard deviation across three random seeds. TD denotes trajectory distillation. The best mean is highlighted in \textbf{bold}.}
\label{tab:progressive_mip_seeds}
\fontsize{9pt}{10.5pt}\selectfont
\renewcommand{\arraystretch}{1.05}
\setlength{\tabcolsep}{2pt}
\resizebox{\linewidth}{!}{
\begin{tabular}{@{}lcccccc@{}}
\toprule
Method & PSNR$\uparrow$ & SSIM$\uparrow$ & LPIPS$\downarrow$ & NIQE$\downarrow$ & DISTS$\downarrow$ & FID$\downarrow$ \\
\midrule
3DSR & 26.01 $\pm$ 0.08 & 0.7381 $\pm$ 0.0009 & 0.2334 $\pm$ 0.0008 & 5.108 $\pm$ 0.004 & 0.1280 $\pm$ 0.0002 & 23.58 $\pm$ 0.33 \\
+ Single-View SR & 26.29 $\pm$ 0.03 & 0.7430 $\pm$ 0.0005 & 0.2351 $\pm$ 0.0002 & 5.376 $\pm$ 0.004 & 0.1226 $\pm$ 0.0003 & 22.76 $\pm$ 0.29 \\
+ Multi-View SR & 26.34 $\pm$ 0.02 & 0.7455 $\pm$ 0.0003 & 0.2214 $\pm$ 0.0002 & 5.048 $\pm$ 0.003 & 0.1227 $\pm$ 0.0002 & 21.40 $\pm$ 0.21 \\
+ Multi-View SR + TD & 26.49 $\pm$ 0.02 & 0.7561 $\pm$ 0.0002 & 0.1947 $\pm$ 0.0002 & \textbf{4.850 $\pm$ 0.012} & 0.1089 $\pm$ 0.0003 & 20.79 $\pm$ 0.22 \\
\begin{tabular}[c]{@{}l@{}}+ Multi-View SR + TD \\ + Detail-Aware Splitting (Ours)\end{tabular} & \textbf{26.53 $\pm$ 0.01} & \textbf{0.7570 $\pm$ 0.0003} & \textbf{0.1940 $\pm$ 0.0001} & 4.885 $\pm$ 0.003 & \textbf{0.1083 $\pm$ 0.0001} & \textbf{20.05 $\pm$ 0.19} \\
\bottomrule
\end{tabular}
}
\end{table}

\begin{table}[!htbp]
\centering
\caption{
Quantitative ablation studies on the Tanks\,\&\,Temples dataset~\citep{knapitsch2017tanks}. We report the mean $\pm$ standard deviation across three random seeds. TD denotes trajectory distillation. The best mean is highlighted in \textbf{bold}.
}
\label{tab:progressive_tt_seeds}
\fontsize{9pt}{10.5pt}\selectfont
\renewcommand{\arraystretch}{1.05}
\setlength{\tabcolsep}{2pt}
\resizebox{\linewidth}{!}{
\begin{tabular}{@{}lcccccc@{}}
\toprule
Method & PSNR$\uparrow$ & SSIM$\uparrow$ & LPIPS$\downarrow$ & NIQE$\downarrow$ & DISTS$\downarrow$ & FID$\downarrow$ \\
\midrule
3DSR & 22.52 $\pm$ 0.04 & 0.7521 $\pm$ 0.0005 & 0.2095 $\pm$ 0.0002 & 4.128 $\pm$ 0.004 & 0.1397 $\pm$ 0.0001 & 29.09 $\pm$ 0.47 \\
+ Single-View SR & 22.63 $\pm$ 0.02 & 0.7578 $\pm$ 0.0004 & 0.2158 $\pm$ 0.0002 & 4.552 $\pm$ 0.003 & 0.1481 $\pm$ 0.0001 & 26.51 $\pm$ 0.40 \\
+ Multi-View SR & 22.75 $\pm$ 0.01 & 0.7625 $\pm$ 0.0004 & 0.2055 $\pm$ 0.0002 & 4.687 $\pm$ 0.005 & 0.1328 $\pm$ 0.0001 & 24.58 $\pm$ 0.19 \\
+ Multi-View SR + TD & 22.82 $\pm$ 0.02 & 0.7696 $\pm$ 0.0002 & 0.1886 $\pm$ 0.0001 & \textbf{3.986 $\pm$ 0.009} & 0.1237 $\pm$ 0.0002 & 22.33 $\pm$ 0.13 \\
\begin{tabular}[c]{@{}l@{}}+ Multi-View SR + TD \\ + Detail-Aware Splitting (Ours)\end{tabular} & \textbf{22.94 $\pm$ 0.01} & \textbf{0.7710 $\pm$ 0.0003} & \textbf{0.1853 $\pm$ 0.0002} & 4.015 $\pm$ 0.005 & \textbf{0.1235 $\pm$ 0.0001} & \textbf{21.56 $\pm$ 0.14} \\
\bottomrule
\end{tabular}
}
\end{table}

On Mip-NeRF~360 and Tanks\,\&\,Temples, the cross-view adapter improves PSNR by 0.05\,dB and 0.12\,dB and reduces FID by 1.36 and 1.93, respectively. Adding trajectory distillation increases PSNR by 0.15\,dB and 0.07\,dB and reduces FID by 0.61 and 2.25, respectively. Detail-aware splitting further improves PSNR by 0.04\,dB and 0.12\,dB and reduces FID by 0.74 and 0.77, respectively. These gains remain positive after averaging over three seeds, with larger PSNR gains from the adapter and splitting on Tanks\,\&\,Temples.
Together, the three components improve all six metrics over the Single-View SR baseline on both datasets. The adapter shares complementary information across views, trajectory distillation lets SR supervision evolve with the 3D reconstruction, and detail-aware splitting helps represent finer structures more effectively. These improvements therefore go beyond replacing the SR backbone alone.

\subsection{Direct Super-Resolution with the Cross-View Adapter}
\label{sec:appendix_direct_sr_adapter}
The cross-view adapter provides smaller PSNR gains on Mip-NeRF~360 than on Tanks\,\&\,Temples after GS optimization. This is because its improvements to SR supervision can become less pronounced after GS optimization. To assess the adapter's effect before 3D reconstruction, we compare Single-View SR and Multi-View SR directly on LR input views from four datasets, without subsequent 3DGS optimization.

\begin{table}[!htbp]
\centering
\caption{Direct SR comparison of the single-view and multi-view latent bridge models on four datasets, without subsequent 3DGS optimization. The best result within each dataset and metric is highlighted in \textbf{bold}.}
\label{tab:direct_sr_adapter}
\fontsize{9pt}{10.5pt}\selectfont
\renewcommand{\arraystretch}{1.05}
\setlength{\tabcolsep}{2pt}
\begin{tabular*}{\textwidth}{@{\extracolsep{\fill}}llcccccc@{}}
\toprule
Dataset & Method & PSNR$\uparrow$ & SSIM$\uparrow$ & LPIPS$\downarrow$ & NIQE$\downarrow$ & DISTS$\downarrow$ & FID$\downarrow$ \\
\midrule
Mip-NeRF~360 & Single-View SR & 29.09 & 0.8531 & 0.1756 & 6.155 & \textbf{0.0899} & 6.51 \\
Mip-NeRF~360 & Multi-View SR & \textbf{29.34} & \textbf{0.8667} & \textbf{0.1683} & \textbf{5.992} & 0.0900 & \textbf{6.44} \\
\midrule
LLFF & Single-View SR & 29.99 & 0.9020 & 0.0944 & 5.138 & 0.0641 & 5.76 \\
LLFF & Multi-View SR & \textbf{30.59} & \textbf{0.9063} & \textbf{0.0825} & \textbf{4.928} & \textbf{0.0573} & \textbf{3.72} \\
\midrule
Tanks \& Temples & Single-View SR & 25.08 & 0.7892 & 0.1451 & \textbf{4.234} & 0.0854 & 11.14 \\
Tanks \& Temples & Multi-View SR & \textbf{25.46} & \textbf{0.7939} & \textbf{0.1380} & 4.246 & \textbf{0.0804} & \textbf{8.55} \\
\midrule
DL3DV & Single-View SR & 30.85 & 0.8850 & 0.1096 & 5.497 & 0.0576 & 4.84 \\
DL3DV & Multi-View SR & \textbf{31.26} & \textbf{0.8929} & \textbf{0.1002} & \textbf{5.181} & \textbf{0.0471} & \textbf{3.15} \\
\bottomrule
\end{tabular*}
\end{table}

As shown in Table~\ref{tab:direct_sr_adapter}, the adapter improves PSNR by 0.25\,dB, 0.60\,dB, 0.38\,dB, and 0.41\,dB on Mip-NeRF~360, LLFF, Tanks\,\&\,Temples, and DL3DV, respectively. It also improves SSIM, LPIPS, and FID across all four datasets. These results provide additional evidence that cross-view interaction benefits restoration across datasets, because nearby views can provide complementary information that helps resolve details that are ambiguous in a single LR image.

\subsection{Trajectory Distillation Explanation}
\label{sec:appendix_td_refinement}

\paragraph{Comparison with 3DSR.}
Our trajectory distillation differs from 3DSR~\citep{threedsr2025} in trajectory initialization and the stage-wise sampling schedule:

\begin{enumerate}
\item \textbf{Trajectory initialization.} Our trajectory starts directly from the encoded LR observation, whereas 3DSR starts from a noise-corrupted latent. The LR starting state already contains the observed content and coarse structure, providing an anchor for recovering missing details.

\item \textbf{Stage-wise sampling schedule.} Trajectory distillation aligns four SR sampling steps with four GS optimization stages, with two benefits:
\begin{itemize}
\item \textbf{Sampling efficiency.} Each GS stage uses one sampling step to obtain a clean HR endpoint prediction, without completing the entire four-step trajectory. Compared with the multiple sampling steps used by 3DSR, this reduces SR sampling overhead.
\item \textbf{Aligned SR and 3DGS refinement.} Each SR prediction guides a corresponding GS optimization stage, while the updated 3D rendering guides subsequent bridge-state evolution. By retaining the bridge state across stages, GS optimization follows the progression of the SR trajectory while also influencing its subsequent evolution, allowing restoration and reconstruction to progressively refine each other.
\end{itemize}
\end{enumerate}

\paragraph{Comparison with fixed pseudo-HR supervision.}
In Table~\ref{tab:trajectory_controls}, trajectory distillation improves PSNR by 0.12\,dB and reduces FID by 0.31 compared with variant (a), while LPIPS, DISTS, and NIQE increase by 0.0029, 0.0032, and 0.091, respectively. Rendering feedback constrains subsequent SR predictions with the evolving 3D representation and can also constrain fine texture. A fixed pseudo-HR target may contain visually sharp but inaccurate details. Because it is generated only once, these errors remain unchanged in the supervision and cannot be revised through 3D rendering feedback. In contrast, trajectory distillation updates its SR predictions through stage-wise supervision and 3D rendering feedback, allowing early inaccuracies to be revised rather than remaining fixed.

\begin{figure*}[!htbp]
\centering
\includegraphics[width=\textwidth]{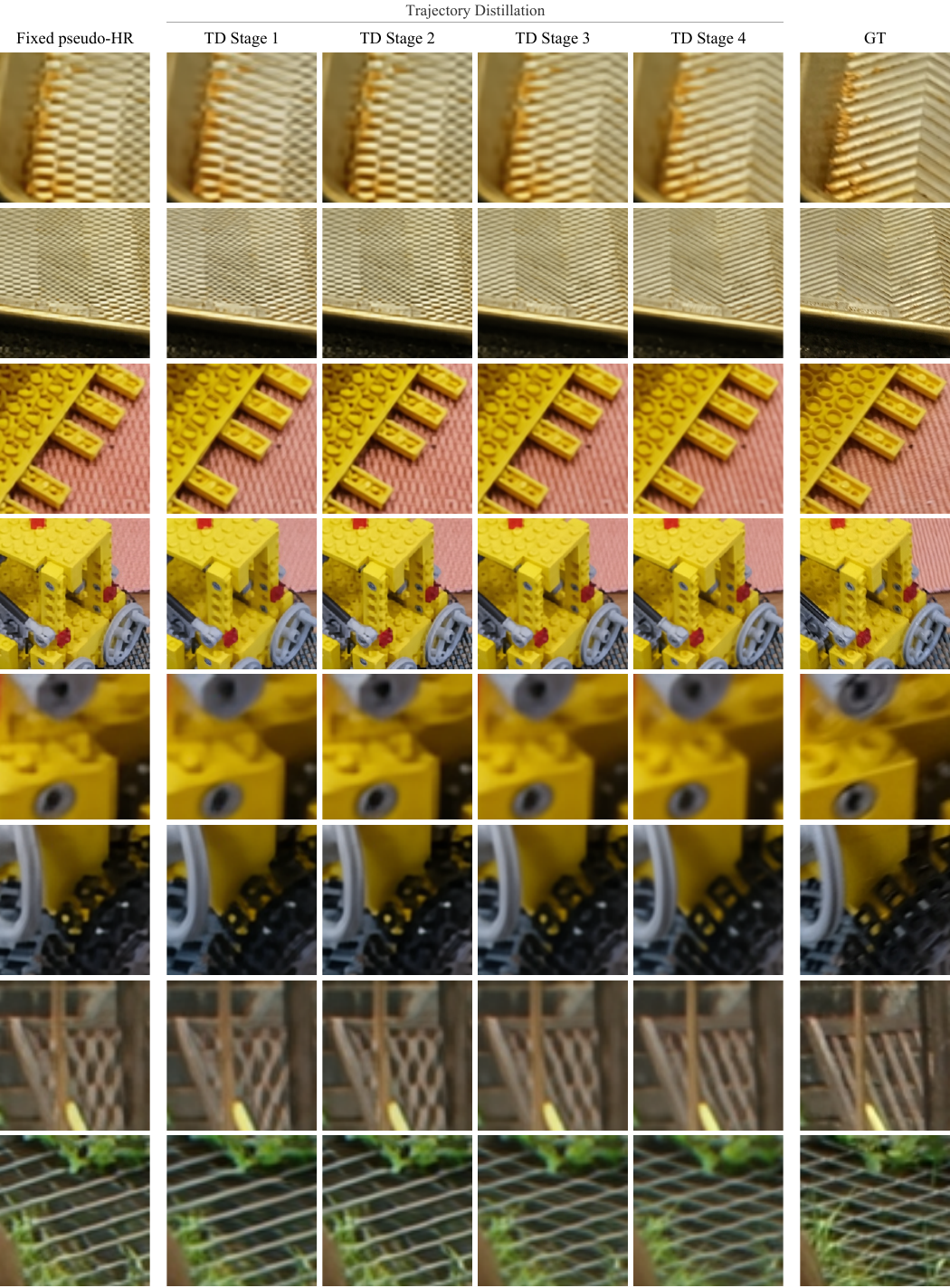}
\caption{
Comparison of fixed pseudo-HR supervision and trajectory distillation
on Mip-NeRF~360~\citep{barron2022mip}
under the $\times8{\to}\times2$ setting.
From left to right: fixed pseudo-HR, SR predictions from
TD Stages~1--4, and ground truth.
}
\label{fig:td_stagewise_mip}
\end{figure*}

\begin{figure*}[!htbp]
\centering
\includegraphics[width=\textwidth]{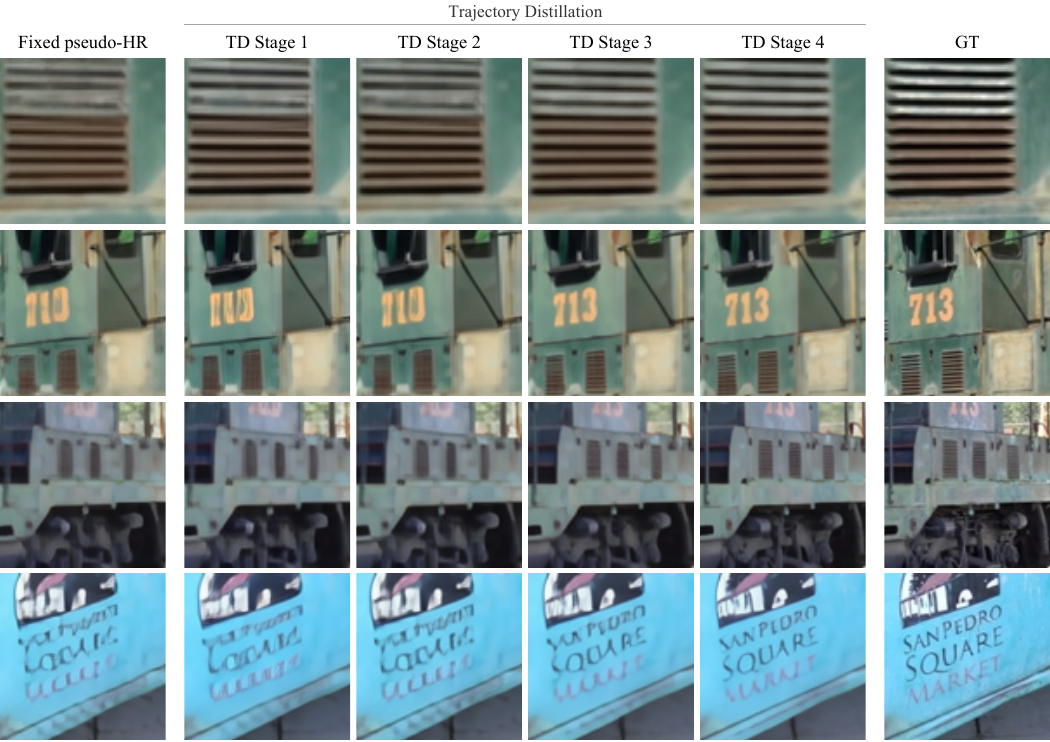}
\caption{
Comparison of fixed pseudo-HR supervision and trajectory distillation
on Tanks\,\&\,Temples
~\citep{knapitsch2017tanks} under the $\times4{\to}\times1$ setting.
From left to right: fixed pseudo-HR, SR predictions from
TD Stages~1--4, and ground truth.
}
\label{fig:td_stagewise_tt}
\end{figure*}

\begin{figure*}[!htbp]
\centering
\includegraphics[width=\textwidth]{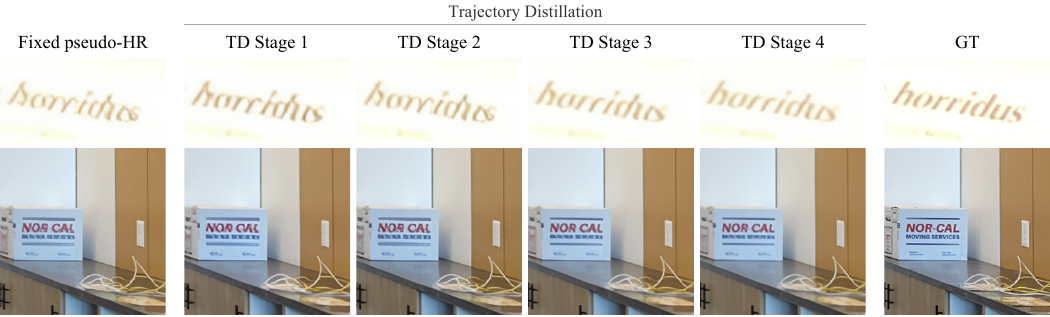}
\caption{
Comparison of fixed pseudo-HR supervision and trajectory distillation
on LLFF~\citep{mildenhall2019llff}
under the $\times8{\to}\times2$ setting.
From left to right: fixed pseudo-HR, SR predictions from
TD Stages~1--4, and ground truth.
}
\label{fig:td_stagewise_llff}
\end{figure*}

\begin{figure*}[!htbp]
\centering
\includegraphics[width=\textwidth]{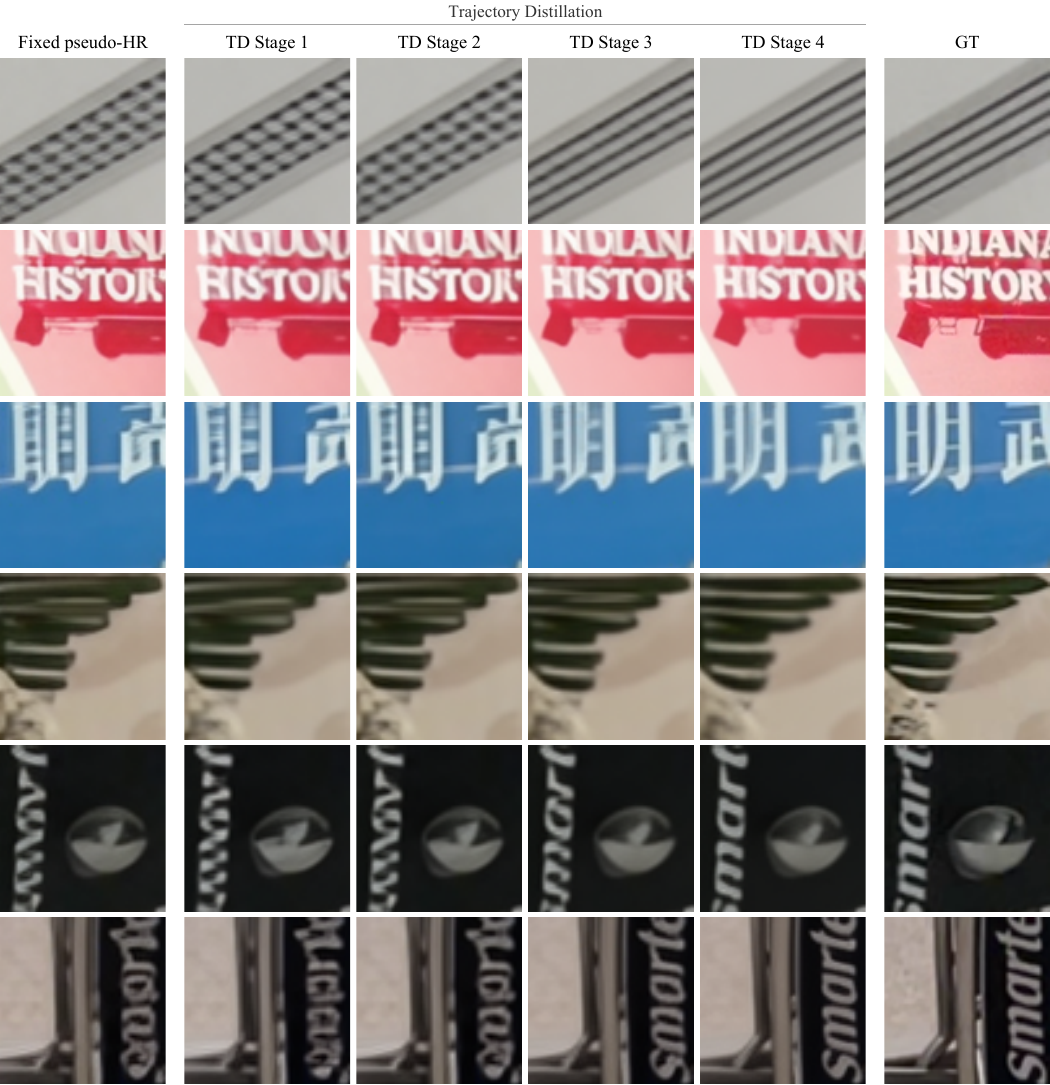}
\caption{
Comparison of fixed pseudo-HR supervision and trajectory distillation
on DL3DV~\citep{ling2024dl3dv}
under the $\times8{\to}\times2$ setting.
From left to right: fixed pseudo-HR, SR predictions from
TD Stages~1--4, and ground truth.
}
\label{fig:td_stagewise_dl3dv}
\end{figure*}

To examine this behavior qualitatively, we compare the fixed pseudo-HR targets with the SR predictions at four successive trajectory distillation stages across four datasets in Figs.~\ref{fig:td_stagewise_mip}--\ref{fig:td_stagewise_dl3dv}. These examples show that trajectory distillation initially produces inaccurate details but refines them in later stages. In contrast, fixed pseudo-HR targets retain their original errors.

Table~\ref{tab:td_stagewise_hr} evaluates the SR predictions against HR references. TD Stage~1 refers to the SR predictions for trajectory distillation stage~1. In Table~\ref{tab:td_stagewise_lr}, we downsample the same SR predictions and compare them with the input LR images to check whether the original content is preserved.

\begin{table}[!htbp]
\centering
\caption{SR accuracy on Mip-NeRF~360~\citep{barron2022mip}. SR predictions are evaluated against HR references during per-scene optimization. The best result for each metric is highlighted in \textbf{bold}.}
\label{tab:td_stagewise_hr}
\fontsize{9pt}{10.5pt}\selectfont
\renewcommand{\arraystretch}{1.05}
\setlength{\tabcolsep}{2pt}
\begin{tabular*}{\linewidth}{@{\extracolsep{\fill}}lcccccc@{}}
\toprule
Variant & PSNR$\uparrow$ & SSIM$\uparrow$ & LPIPS$\downarrow$ & NIQE$\downarrow$ & DISTS$\downarrow$ & FID$\downarrow$ \\
\midrule
Fixed pseudo-HR & 27.59 & 0.7888 & 0.1147 & \textbf{5.009} & \textbf{0.0707} & 7.05 \\
TD Stage 1 & 27.43 & 0.8023 & 0.1151 & 5.871 & 0.0830 & 6.67 \\
TD Stage 2 & 28.91 & 0.8316 & 0.1111 & 5.618 & 0.0768 & 6.02 \\
TD Stage 3 & 30.22 & 0.8622 & 0.1081 & 5.236 & 0.0767 & 5.36 \\
TD Stage 4 & \textbf{30.54} & \textbf{0.8747} & \textbf{0.1070} & 5.112 & 0.0719 & \textbf{4.95} \\
\bottomrule
\end{tabular*}
\end{table}

\begin{table}[!htbp]
\centering
\caption{LR observation consistency on Mip-NeRF~360~\citep{barron2022mip}. We downsample the SR predictions and compare them with the input LR images. The best result for each metric is highlighted in \textbf{bold}.}
\label{tab:td_stagewise_lr}
\fontsize{9pt}{10.5pt}\selectfont
\renewcommand{\arraystretch}{1.05}
\setlength{\tabcolsep}{2pt}
\begin{tabular*}{\linewidth}{@{\extracolsep{\fill}}lccc@{}}
\toprule
Variant & PSNR$\uparrow$ & SSIM$\uparrow$ & LPIPS$\downarrow$ \\
\midrule
Fixed pseudo-HR & 34.99 & 0.9784 & 0.0106 \\
TD Stage 1 & 35.51 & 0.9830 & 0.0086 \\
TD Stage 2 & 35.96 & 0.9867 & 0.0079 \\
TD Stage 3 & 36.08 & \textbf{0.9873} & \textbf{0.0060} \\
TD Stage 4 & \textbf{36.12} & 0.9868 & 0.0065 \\
\bottomrule
\end{tabular*}
\end{table}

Compared with fixed pseudo-HR, the final stage improves PSNR from 27.59\,dB to 30.54\,dB and SSIM from 0.7888 to 0.8747, while reducing LPIPS from 0.1147 to 0.1070 and FID from 7.05 to 4.95. After downsampling, the final stage also improves PSNR from 34.99\,dB to 36.12\,dB and SSIM from 0.9784 to 0.9868, while reducing LPIPS from 0.0106 to 0.0065. These results show that trajectory distillation produces more faithful SR predictions and better preserves the input content in this example. The shared 3D reconstruction is constrained by the input LR images. Rendering feedback from this reconstruction helps preserve the observed content and revise inaccurate details in later SR predictions. 

\subsection{Analysis of Detail-Aware Gaussian Splitting}
\label{sec:appendix_splitting_analysis}

\paragraph{Interpretation of the projected gradient.}
The pseudo-HR and LR losses play complementary roles in Gaussian refinement. The LR loss constrains content supported by the observations, whereas the pseudo-HR loss also encourages the recovery of finer structures. Eq.~\eqref{eq:detail_specific_gradient} extracts $q_{i,n}$ by removing from $g_{i,n}^{\mathrm{HR}}$ the component aligned with the current LR-fidelity gradient $g_{i,n}^{\mathrm{LR}}$.

When the projection is applied, it satisfies $\langle q_{i,n},g_{i,n}^{\mathrm{LR}}\rangle=0$ and $\langle q_{i,n},g_{i,n}^{\mathrm{HR}}\rangle=\|q_{i,n}\|_2^2$. An infinitesimal displacement of $\mu_i$ along $-q_{i,n}$ would decrease $\mathcal{L}_{k,v}^{\mathrm{HR}}$ while having no first-order effect on $\mathcal{L}_{k,v}^{\mathrm{LR}}$. The projected gradient $q_{i,n}$ therefore captures a positional refinement requested by the SR target beyond the current LR-gradient direction. We use this distinction to guide splitting. Following Eq.~\eqref{eq:detail_axis_selection}, we accumulate the directional energy of $q_{i,n}$ and split the selected Gaussian along the principal axis with the strongest signal. The two child Gaussians can then adjust to represent finer structures.

\paragraph{Comparison of splitting directions.}

We compare standard splitting, deterministic longest-axis splitting, raw-gradient-based splitting, and our detail-aware splitting on Mip-NeRF~360 in Table~\ref{tab:splitting_axis_comparison}, keeping all other settings the same. For standard splitting, we retain the original splitting rule used in 3DSR, which randomly samples the positions of two child Gaussians from the parent distribution. For deterministic longest-axis splitting, we select the parent Gaussian's principal axis with the largest scale. For raw-gradient-based splitting, we replace $q_{i,n}$ with $g_{i,n}^{\mathrm{HR}}$ when accumulating outer products in Eq.~\eqref{eq:detail_axis_selection}.

\begin{table}[!htbp]
\centering
\caption{Comparison of splitting strategies on Mip-NeRF~360~\citep{barron2022mip}. \#G denotes the average number of Gaussians per scene.
The best result for each metric is highlighted in \textbf{bold}.}
\label{tab:splitting_axis_comparison}
\fontsize{9pt}{10.5pt}\selectfont
\renewcommand{\arraystretch}{1.05}
\setlength{\tabcolsep}{2pt}
\begin{tabular*}{\textwidth}{@{\extracolsep{\fill}}lccccccc@{}}
\toprule
Method & \#G (M)$\downarrow$ & PSNR$\uparrow$ & SSIM$\uparrow$ & LPIPS$\downarrow$ & NIQE$\downarrow$ & DISTS$\downarrow$ & FID$\downarrow$ \\
\midrule
Standard Splitting & 6.888 & 26.51 & 0.7561 & 0.1947 & \textbf{4.856} & 0.1088 & 20.71 \\
Longest-axis splitting & 6.819 & 26.45 & 0.7555 & 0.1949 & 4.910 & 0.1089 & 20.32 \\
Raw-gradient-based splitting & 6.532 & 26.46 & 0.7564 & 0.1957 & 4.896 & 0.1097 & 20.51 \\
Detail-aware splitting (ours) & \textbf{6.374} & \textbf{26.53} & \textbf{0.7570} & \textbf{0.1940} & 4.885 & \textbf{0.1083} & \textbf{20.05} \\
\bottomrule
\end{tabular*}
\end{table}

Our detail-aware splitting achieves the best PSNR, SSIM, LPIPS, DISTS, and FID, and the second-best NIQE, while using the fewest Gaussians. Compared with standard splitting, it uses approximately 7.5\% fewer Gaussians, reducing the number of primitives processed during rendering. Removing the LR-aligned gradient component guides splitting toward additional SR-induced refinement, helping the child Gaussians represent finer structures more effectively.

\subsection{Training Cost and Reconstruction Efficiency}
\label{sec:appendix_compute_cost}

The computational cost of our pipeline consists of two parts: one-time SR model training and per-scene reconstruction.

\paragraph{One-time SR model training.}
The training of our SR model takes approximately 300 A100 GPU-hours on A100 80\,GB GPUs. We use the pretrained Lens backbone rather than training the backbone from scratch. Peak training memory is approximately 66\,GiB, with a batch size of four images per GPU. The resulting SR model is frozen and reused across all scenes, so this training is not repeated for each reconstruction.

\paragraph{Reconstruction.}
In addition to the comparison of the number of Gaussians and rendering speeds in Tables~\ref{tab:efficiency} and~\ref{tab:efficiency_mipnerf360}, we additionally compare the average reconstruction time per scene and peak device memory with 3DSR and SplatSuRe on Mip-NeRF~360~\citep{barron2022mip} in Table~\ref{tab:reconstruction_runtime_memory}. The reconstruction time is measured end-to-end, including LR-GS initialization, SR inference, and GS optimization, performed on A100 80\,GB GPUs.

\begin{table}[!htbp]
\centering
\caption{Comparison of reconstruction time and peak device memory on Mip-NeRF~360~\citep{barron2022mip}. The best result for each metric is highlighted in \textbf{bold}.}
\label{tab:reconstruction_runtime_memory}
\fontsize{9pt}{10.5pt}\selectfont
\renewcommand{\arraystretch}{1.05}
\setlength{\tabcolsep}{2pt}
\begin{tabular*}{\linewidth}{@{\extracolsep{\fill}}lcc@{}}
\toprule
Method & Average reconstruction time & Peak device memory \\
\midrule
3DSR & 266 min & 30 GiB \\
SplatSuRe & 149 min & \textbf{18 GiB} \\
\textbf{Ours} & \textbf{138 min} & 47 GiB \\
\bottomrule
\end{tabular*}
\end{table}

Processing multiple views jointly in our SR model introduces additional memory overhead. However, our method reduces average reconstruction time by approximately 48\% compared with 3DSR and 7\% compared with SplatSuRe. Our method is faster than 3DSR for two main reasons. First, our four-step SR bridge provides a clean HR target using only one sampling step at each GS stage, reducing SR sampling overhead compared with the multiple sampling steps used by 3DSR. Second, our detail-aware splitting produces fewer Gaussians than 3DSR, lowering the cost of rendering and gradient computation during GS optimization.

\subsection{Comparison with 3DSR-Style Iterative Recovery}
\label{sec:appendix_recovery_scheme}

We conduct two comparisons between trajectory distillation and 3DSR-style iterative recovery.

First, in Tables~\ref{tab:progressive_mip_seeds} and~\ref{tab:progressive_tt_seeds}, we compare 3DSR + Multi-View SR and 3DSR + Multi-View SR + TD variants using standard splitting, keeping other settings the same. The former uses 3DSR-style iterative recovery, whereas the latter uses trajectory distillation. Adding trajectory distillation improves all six metrics on both datasets. It increases PSNR by 0.15\,dB and reduces FID by 0.61 on Mip-NeRF~360, and reduces FID by 2.25 on Tanks\,\&\,Temples.

Second, we replace trajectory distillation in our full model with 3DSR-style iterative recovery, keeping other settings the same. The comparison is shown in Table~\ref{tab:td_vs_3dsr_style}.

\begin{table}[!htbp]
\centering
\caption{Comparison of trajectory distillation and 3DSR-style iterative recovery in our full model. The best result within each dataset and metric is highlighted in \textbf{bold}.}
\label{tab:td_vs_3dsr_style}
\fontsize{9pt}{10.5pt}\selectfont
\renewcommand{\arraystretch}{1.05}
\setlength{\tabcolsep}{2pt}
\begin{tabular*}{\textwidth}{@{\extracolsep{\fill}}llcccccc@{}}
\toprule
Dataset & Recovery scheme & PSNR$\uparrow$ & SSIM$\uparrow$ & LPIPS$\downarrow$ & NIQE$\downarrow$ & DISTS$\downarrow$ & FID$\downarrow$ \\
\midrule
Mip-NeRF~360 & 3DSR-style iterative recovery & 26.49 & 0.7512 & 0.2208 & 5.487 & 0.1173 & 20.84 \\
Mip-NeRF~360 & Trajectory distillation & \textbf{26.53} & \textbf{0.7570} & \textbf{0.1940} & \textbf{4.885} & \textbf{0.1083} & \textbf{20.05} \\
\midrule
Tanks\,\&\,Temples & 3DSR-style iterative recovery & 22.71 & 0.7520 & 0.2442 & 4.720 & 0.1474 & 24.43 \\
Tanks\,\&\,Temples & Trajectory distillation & \textbf{22.94} & \textbf{0.7710} & \textbf{0.1853} & \textbf{4.015} & \textbf{0.1235} & \textbf{21.56} \\
\midrule
LLFF & 3DSR-style iterative recovery & 24.57 & 0.7670 & 0.2100 & 5.641 & 0.1342 & \textbf{22.89} \\
LLFF & Trajectory distillation & \textbf{24.66} & \textbf{0.7730} & \textbf{0.1708} & \textbf{5.017} & \textbf{0.1194} & 23.00 \\
\midrule
DL3DV & 3DSR-style iterative recovery & 28.79 & 0.8710 & 0.1667 & 5.883 & 0.1148 & 19.01 \\
DL3DV & Trajectory distillation & \textbf{29.11} & \textbf{0.8840} & \textbf{0.1224} & \textbf{5.207} & \textbf{0.0933} & \textbf{11.75} \\
\bottomrule
\end{tabular*}
\end{table}

As shown in Table~\ref{tab:td_vs_3dsr_style}, trajectory distillation improves PSNR, SSIM, LPIPS, NIQE, and DISTS on all four datasets. FID decreases from 20.84 to 20.05 on Mip-NeRF~360 and from 24.43 to 21.56 on Tanks\,\&\,Temples, and from 19.01 to 11.75 on DL3DV. These results support the benefit of trajectory distillation over 3DSR-style iterative recovery under the same SR backbone.

\begin{figure*}[!t]
\centering
\includegraphics[
    width=\textwidth,
    height=0.82\textheight,
    keepaspectratio
]{figs/qualitative_llff_crops.pdf}
\caption{Qualitative comparison on
LLFF~\citep{mildenhall2019llff} under the
$\times8{\to}\times2$ setting.}
\label{fig:qual_llff}
\end{figure*}

\end{document}